\documentclass{article} 
\usepackage{iclr2027_conference,times}

\usepackage{newtxtext,newtxmath}
\usepackage{microtype}
\usepackage{amsmath,mathtools}
\usepackage{booktabs,tabularx,array,multirow}
\usepackage{enumitem}
\usepackage{xcolor}
\usepackage{graphicx}
\usepackage{tikz}
\usetikzlibrary{arrows.meta,positioning,fit,calc,decorations.pathreplacing}
\usepackage{listings}
\usepackage[most]{tcolorbox}

\lstdefinestyle{promptstyle}{
    basicstyle=\ttfamily\small,
    breaklines=true,
    breakatwhitespace=false,
    columns=fullflexible,
    keepspaces=true,
    showstringspaces=false
}

\newtcolorbox{videoprompt}[1]{
    title={#1},
    colback=gray!5,
    colframe=black!50,
    boxrule=0.5pt,
    arc=2mm,
    breakable
}
\usepackage{hyperref}
\usepackage{fancyhdr}
\usepackage{caption}
\usepackage{flafter}
\usepackage{url}

\usepackage{float}

\definecolor{lodblue}{HTML}{2F5F8F}
\definecolor{lodorange}{HTML}{D96B3B}
\definecolor{lodteal}{HTML}{74A9A8}
\definecolor{lodlight}{HTML}{EEF3F7}
\definecolor{lodgray}{HTML}{6B7280}
\definecolor{lodred}{HTML}{A33A3A}

\newcolumntype{Y}{>{\raggedright\arraybackslash}X}
\newcolumntype{C}{>{\centering\arraybackslash}X}


\title{Level of Detail Attention: Allocating Resolution Instead of Sparsity}

\author{Daniel Goldstein\\
Featherless AI\\
EleutherAI\\
dan@featherless.ai
\And
Masahiro Shimose\\
OpenMOSE
\And
Eugene Cheah\\
Featherless AI\\
EleutherAI\\
eugene@featherless.ai
}

\newif\ifarxiv
\arxivtrue        

\ifarxiv
  \iclrfinalcopy
\fi

\begin{document}

\maketitle

\ifarxiv
  \lhead{Preprint}
\fi

\begin{abstract}
Most sparse attention methods attend to a subset of keys, ignoring the rest and thereby amplifying any mistakes while entirely removing the ignored set from softmax normalization. We introduce Level of Detail (LoD) Attention, a training-free approximation to dense softmax attention that represents less important keys and values at reduced resolution instead of discarding them. For language inference, LoD requires no changes to pretrained model weights and achieves $O(N^{3/2})$ prefill work and $O(N^{1/2})$ work per decode step. Experiments on Qwen3.8 and K2 Horizon show that LoD largely preserves aggregate quality. On Qwen3.8, two-tier LoD accelerates attention computation by over 6x during both prefill and decode in our 128K prompt batch size 8 benchmarks. Its similarity-based grouping scheme also permits the reduction of the LLM key-value cache to a compact INT4 representation, saving VRAM with little additional aggregate quality loss. To show the versatility of our method across modalities we also demonstrate LoD for MiniMax-H3 video generation.
\ificlrfinal
We release our code under the Apache 2 license at \url{https://github.com/featherless-ai/LoD-paper}.
\else
We will release our code under the Apache 2 license.
\fi

\end{abstract}

\section{Introduction}

Transformers attend to one key-value (KV) pair for each context token. This provides reliable recall, but attention work grows with context length. The usual response is sparse attention: estimate which keys or blocks matter and attend only to those. When the estimate is incorrect, important keys get ignored and end up contributing nothing. Even when it is correct, the weight distribution of the remaining keys is distorted because softmax now divides by a smaller denominator. This mismatch can make it difficult to apply attention sparsity at inference time to traditional pretrained model weights.

We propose grouping the key-value entries into a hierarchy of similarity regions, drilling down into important regions, and then attending to a mix of less important region summaries and more important region key-value entries. This way, even an incorrect estimate still provides attendance to important keys, albeit in summary form. For the population-only summary estimator used in language LoD, retaining closed summaries always brings the softmax denominator closer to dense attention than omitting the same regions. We also always attend to a small local region of KVs surrounding the current query.

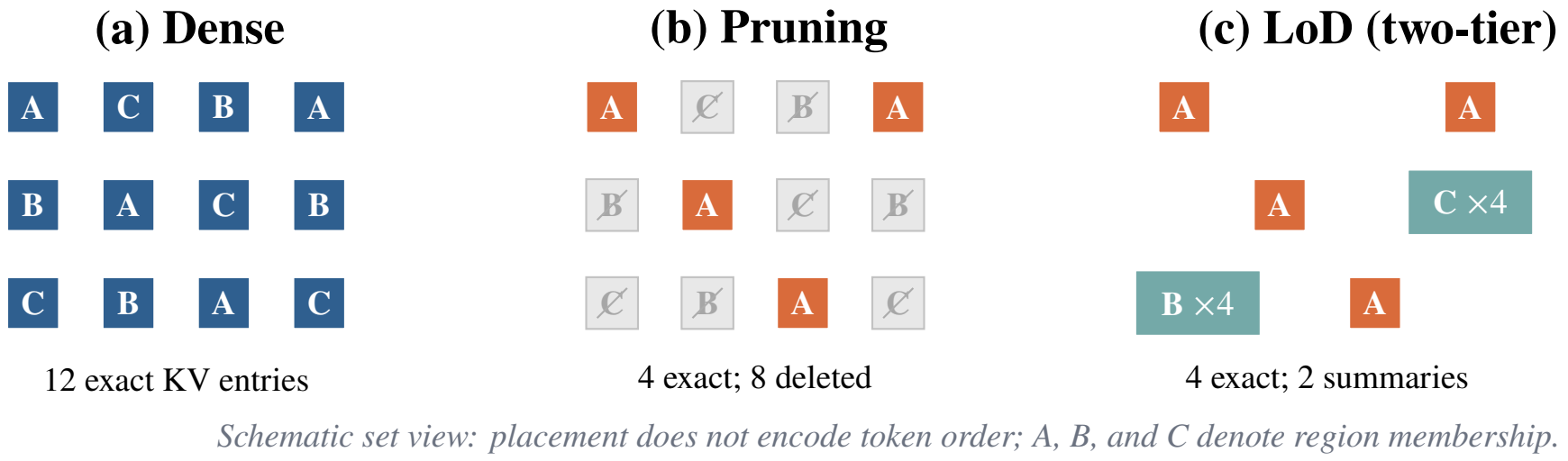
\begin{figure}[t]
\centering
\begin{tikzpicture}[x=1cm,y=1cm,font=\small]
  \tikzset{kv/.style={draw=white,minimum width=0.38cm,minimum height=0.38cm,inner sep=0pt,font=\scriptsize\bfseries,text=white},
           exact/.style={kv,fill=lodorange},
           dense/.style={kv,fill=lodblue},
           gone/.style={kv,fill=gray!18,draw=gray!48,text=gray!70},
           summary/.style={draw=white,fill=lodteal,minimum width=0.92cm,minimum height=0.48cm,inner sep=1pt,align=center,text=white,font=\scriptsize\bfseries}}

  \node[font=\bfseries] at (1.15,1.28) {(a) Dense};
  \foreach \x/\y in {0/0.72,2.1/0.72,0.7/0,1.4/-0.72}{\node[dense] at (\x,\y) {A};}
  \foreach \x/\y in {1.4/0.72,0/0,2.1/0,0.7/-0.72}{\node[dense] at (\x,\y) {B};}
  \foreach \x/\y in {0.7/0.72,1.4/0,0/-0.72,2.1/-0.72}{\node[dense] at (\x,\y) {C};}
  \node[align=center,font=\scriptsize] at (1.05,-1.28) {12 exact KV entries};

  \begin{scope}[xshift=4.25cm]
    \node[font=\bfseries] at (1.15,1.28) {(b) Pruning};
    \foreach \x/\y in {0/0.72,2.1/0.72,0.7/0,1.4/-0.72}{\node[exact] at (\x,\y) {A};}
    \foreach \x/\y/\g in {1.4/0.72/B,0/0/B,2.1/0/B,0.7/-0.72/B,0.7/0.72/C,1.4/0/C,0/-0.72/C,2.1/-0.72/C}{
      \node[gone] at (\x,\y) {\g};
      \draw[gray!65,line width=0.4pt] ($(\x,\y)+(-0.11,-0.11)$) -- ($(\x,\y)+(0.11,0.11)$);
    }
    \node[align=center,font=\scriptsize] at (1.05,-1.28) {4 exact; 8 deleted};
  \end{scope}

  \begin{scope}[xshift=8.45cm]
    \node[font=\bfseries] at (1.42,1.28) {(c) LoD (two-tier)};
    \foreach \x/\y in {0/0.72,2.1/0.72,0.7/0,1.4/-0.72}{\node[exact] at (\x,\y) {A};}
    \node[summary] at (0.10,-0.72) {B $\times4$};
    \node[summary] at (2.10,0.02) {C $\times4$};
    \node[align=center,font=\scriptsize] at (1.05,-1.28) {4 exact; 2 summaries};
  \end{scope}

  \node[font=\scriptsize\itshape,text=lodgray,align=center] at (6.28,-1.72)
    {Schematic set view: placement does not encode token order; A, B, and C denote region membership.};
\end{tikzpicture}
\caption{Dense attention reads every KV entry. Pruning deletes entries and renormalizes the survivors. In the two-tier form of LoD, the selected region A is represented by its original KV pairs, while regions B and C each contribute one population-corrected summary. Region members are deliberately shown noncontiguously because LLM regions are semantic rather than positional.}
\label{fig:idea}
\end{figure}

In LoD, less important similarity regions remain "closed" with each contributing one KV region summary, while more important regions are "opened". In our simplest two-tier form, open regions contribute their entire set of KV pairs. Our recursive three-tier form refines those open regions yet again, opening the most important two fixed-capacity pages from within. In this form, open pages contribute their entire set of KV pairs, and open regions contribute a summary of their disjoint remainder (with those KV pairs discounted). Figure~\ref{fig:idea} contrasts pruning with the two-tier rule; the recursive rule is defined in Section~\ref{sec:method}.

The LoD framework separates the resolution frontier from region construction, routing, and summary estimation. For application to pretrained language models, we form growable regions using scheduled append-and-merge updates similarly to Key-Value Means (KVM) \citep{goldstein2026keyvaluemeanstransformersexpandable} or Online Vector Quantization (OVQ) \citep{alonso2026onlinevectorquantizedattention}. In our three-tier mode, we subdivide these regions into pages of up to 16 KV pairs. Our LLM applications do $O(N^{3/2})$ prefill work and $O(N^{1/2})$ work per decode step.

For video, we use a two-tier model with regions as 64-token pages from 4x4x4 spatiotemporal neighborhoods for video and 64-token temporal neighborhoods for audio. The first tier summarizes each of these pages into a mean query summary and mean KV summary, and we choose a subset to open. Our choice of similarity metric is slightly different than for language LoD. 

The application to both language and video demonstrates that LoD has uses as a modality-independent attention primitive rather than just a single-purpose cache trick. Both instantiations jointly normalize exact entries and closed summaries through a single softmax. They differ in region construction, routing, and the estimator used for closed-summary mass. Every key is covered once, either exactly or at reduced resolution through a disjoint aggregate summary. Under the schedules used here, language LoD has \(O(N^{3/2})\) total attention work, while hard-capped Video LoD limits optional exact promotions to \(O(N^{3/2})\) interactions.

Our video implementation prioritizes practical GPU performance at the evaluated sequence lengths. With fixed 64-token pages, global proxy routing costs \(O(N^2/64^2)\), while retaining one summary per closed page costs \(O(N^2/64)\). With a hard-cap allocation, optional exact promotions are limited to \(cN^{3/2}\) interactions. Consequently, the complete released video operator remains asymptotically quadratic, although its substantially reduced interaction count and GPU-oriented implementation provide practical speedups. A deeper summary and routing hierarchy that groups closed pages could make the video construction subquadratic, but we leave that design to future work.

LoD is a general resolution-allocation principle; subquadratic language attention is one particularly effective scheduling instance, not a required property of every implementation.

Our main contributions are:
\begin{itemize}
  \item A mathematical definition of level-of-detail attention in which every original KV pair is represented exactly once at an active resolution frontier - the disjoint collection of exact KV entries and closed summaries presented to the final softmax.
  \item A weight-preserving retrofit for pretrained LLMs, with online semantic regions, region-owned exact pages, and a square-root schedule that gives $O(N^{3/2})$ sequence attention work.
  \item A recursive three-tier implementation that opens the two highest-scoring pages per routed region, keeps the disjoint residual summarized, and merges coarse, local, and exact-page branches by log-sum-exp (LSE).
  \item Region-owned mean-residual INT4 storage that cuts LLM allocated recursive KV-cache storage increasingly with context length and by over 50\% by 128K, while recursive routing limits reconstruction costs to the small exact frontier rather than the full history.
  \item A locality-based video instantiation of the LoD resolution-frontier framework, using spatiotemporal pages and a key-cancellation correction to summary mass, with measured denoising speedups and limited quality comparisons.
\end{itemize}

\section{Level-of-Detail Attention}
\label{sec:method}

\subsection{KV entries, regions, and pages}

A base attention item is one key-value pair $(k_i,v_i)$. We call it a \emph{KV entry}. Let a query $q$ assign attention logit $x_i=s(q,k_i)$, where $s$ includes the model's native scaling and positional transformation. Separate the KV entries into local and remote segments by keeping a block local window around each query. Partition the remote KV entries into disjoint regions $r\in\mathcal R$.

For any nonempty set of entries $A$, define its exact partition mass and value numerator as
\begin{equation}
Z_A(q)=\sum_{i\in A}e^{x_i},\qquad
N_A(q)=\sum_{i\in A}e^{x_i}v_i.
\label{eq:exact-region}
\end{equation}
Let $n_A=|A|$, $K_A=\sum_{i\in A}k_i$, $V_A=\sum_{i\in A}v_i$, $\bar k_A=K_A/n_A$, and $\bar v_A=V_A/n_A$. The population-only coarse estimator used in our language instantiation is
\begin{equation}
\widetilde Z_A(q)=n_A e^{s(q,\bar k_A)},\qquad
\widetilde N_A(q)=\widetilde Z_A(q)\bar v_A.
\label{eq:coarse-region}
\end{equation}
Equivalently, the set contributes one summary logit $s(q,\bar k_A)+\log n_A$. The $\log n_A$ term is essential: without it, a summary representing 50 KV entries would compete as though it represented one. The frontier assembly below also accommodates modified summary estimators. Our video instantiation adds a key-cancellation correction to closed-summary logits (Section~\ref{sec:video}).

For bounded refinement, each region $r$ may additionally be partitioned into fixed-capacity pages $\mathcal P_r$. Pages are disjoint and cover the region. Each page stores its original KV entries plus its own count and key/value sums. In the LLM implementation, a KV entry that ages out of the local segment is first assigned to a semantic region, then given a stable region-local ordinal and packed into that region's pages; entries in a page need not be consecutive in the original sequence, but are added in order. 

\subsection{Two-tier and recursive three-tier frontiers}

\begin{figure}[h]
\centering
\resizebox{\textwidth}{!}{%
\begin{tikzpicture}[font=\small,>=Latex]
\tikzset{
 reg/.style={draw=lodblue,rounded corners=2pt,minimum width=3.0cm,minimum height=0.62cm,fill=lodlight,align=center},
 pg/.style={draw=lodteal,minimum width=0.52cm,minimum height=0.40cm,fill=lodteal!15},
 selpg/.style={draw=lodorange,very thick,minimum width=0.52cm,minimum height=0.40cm,fill=lodorange!18},
 exactleaf/.style={circle,draw=lodorange,fill=lodorange,minimum size=0.22cm,inner sep=0pt},
 sum/.style={draw=lodteal,rounded corners=1pt,fill=lodteal!20,minimum width=1.65cm,minimum height=0.45cm,align=center}
}
\draw[rounded corners=3pt,gray!40] (0,1.75) rectangle (7.65,5.1);
\draw[rounded corners=3pt,gray!40] (8.05,1.75) rectangle (15.95,5.1);
\node[font=\bfseries] at (3.82,4.78) {(a) Flat two-tier};
\node[font=\bfseries] at (12.00,4.78) {(b) Recursive three-tier};

\node[reg] (fa) at (2.15,4.0) {region A -- routed};
\node[reg] (fb) at (5.65,4.0) {region B -- closed};
\node[anchor=east,text=lodgray] at (1.0,3.05) {pages};
\foreach \x in {1.35,1.95,2.55,3.15} {\node[pg] at (\x,3.05) {};}
\foreach \x in {4.75,5.35,5.95,6.55} {\node[pg] at (\x,3.05) {};}
\draw[->,lodorange,thick] (fa.south) -- (2.15,3.35);
\draw[->,lodteal,thick] (fb.south) -- (5.65,2.35);
\node[anchor=east,text=lodgray] at (1.0,2.15) {final};
\foreach \x in {1.20,1.58,1.96,2.34,2.72,3.10} {\node[exactleaf] at (\x,2.15) {};}
\node[sum] at (5.65,2.15) {B summary};

\node[reg] (ra) at (10.25,4.0) {region A -- routed};
\node[reg] (rb) at (13.85,4.0) {region B -- closed};
\node[anchor=east,text=lodgray] at (9.1,3.05) {pages};
\foreach \x in {9.45,10.05,10.65,11.25} {\node[pg] at (\x,3.05) {};}
\node[selpg] at (10.65,3.05) {};
\foreach \x in {12.95,13.55,14.15,14.75} {\node[pg] at (\x,3.05) {};}
\draw[->,lodorange,thick] (ra.south) -- (10.25,3.35);
\draw[->,lodorange,thick] (10.65,2.80) -- (9.92,2.35);
\draw[->,lodteal,thick] (11.05,2.80) -- (11.62,2.35);
\draw[->,lodteal,thick] (rb.south) -- (13.85,2.35);
\node[anchor=east,text=lodgray] at (9.1,2.15) {final};
\foreach \x in {9.42,9.77,10.12,10.47} {\node[exactleaf] at (\x,2.15) {};}
\node[sum] at (11.65,2.15) {A residual};
\node[sum] at (13.90,2.15) {B summary};

\node[align=center,font=\footnotesize,text=lodgray] at (8.0,1.5) {Semantic ownership only; horizontal placement does not represent token position.};
\end{tikzpicture}%
}
\caption{Two-tier and recursive LLM layouts. A \emph{KV entry} is one original key-value pair. Regions own disjoint pages, and pages own disjoint KV entries. In the two-tier form, an open (routed) region is fully exact. In the recursive three-tier form, page summaries are an intermediate routing level: opened pages become exact while all other pages of that routed region are represented by one residual summary. The always-exact local field is omitted.}
\label{fig:tiers}
\end{figure}
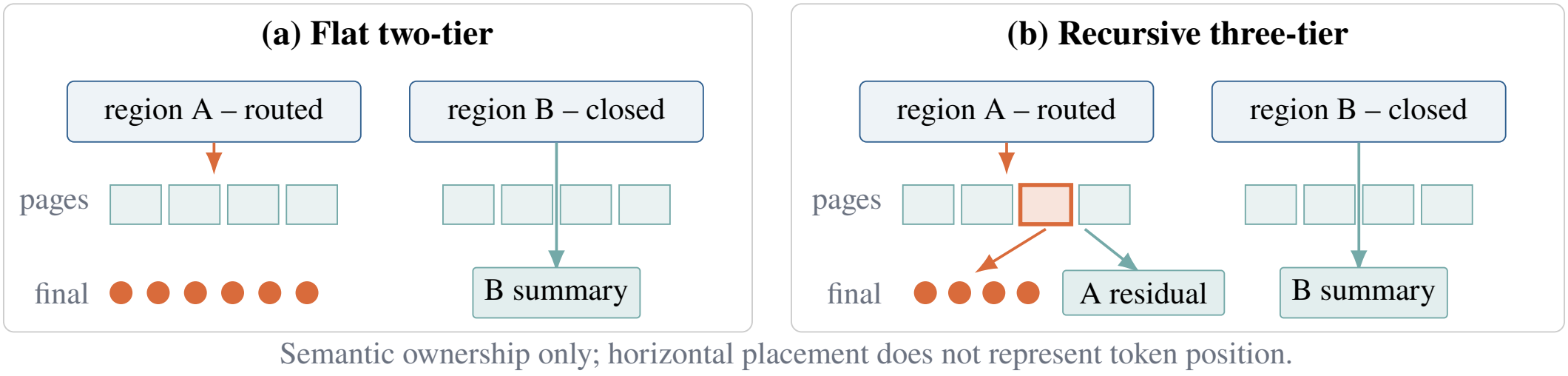

Let $O(q)$ be the open regions selected for refinement, typically the top eight highest scoring regions, and let $(Z_{\mathrm{loc}},N_{\mathrm{loc}})$ denote an always-exact local or prefix field. The two-tier operator replaces every open region summary with all of that region's original KV entries:
\begin{equation}
\operatorname{LOD}_{\mathrm{two-tier}}(q)=
\frac{N_{\mathrm{loc}}+\sum_{r\notin O(q)}\widetilde N_r+\sum_{r\in O(q)}N_r}
     {Z_{\mathrm{loc}}+\sum_{r\notin O(q)}\widetilde Z_r+\sum_{r\in O(q)}Z_r}.
\label{eq:lod}
\end{equation}
A selected region's summary is switched off when its KV entries are switched on, so there is no double counting. Opening every region in this two-tier form recovers dense attention exactly.

Our LLM implementation also provides a recursive three-level variant for
decode. After routing to a region $r$, it scores the summaries of pages
inside that region and opens up to the two highest-scoring distinct pages.
Let $m_r=\min\{2,|\mathcal P_r|\}$. The selected page set is
\begin{equation}
S_r(q)\in
\underset{\substack{S\subseteq\mathcal P_r\\|S|=m_r}}{\arg\max}
\sum_{p\in S}\left[s(q,\bar k_p)+\log n_p\right],
\label{eq:best-page}
\end{equation}
with ties broken deterministically. Define the opened entries and the
remaining residual as
\begin{equation}
U_r(q)=\bigcup_{p\in S_r(q)}p,\qquad
R_r(q)=r\setminus U_r(q).
\end{equation}
Only the KV entries in $U_r(q)$ receive exact attention. The rest of the
routed region is represented by one residual summary, whose statistics are
\begin{equation}
\begin{aligned}
n_{R_r(q)} &= n_r-\sum_{p\in S_r(q)}n_p,\\
K_{R_r(q)} &= K_r-\sum_{p\in S_r(q)}K_p,\\
V_{R_r(q)} &= V_r-\sum_{p\in S_r(q)}V_p.
\end{aligned}
\end{equation}
Using these statistics in Eq.~\eqref{eq:coarse-region} gives
\begin{equation}
\operatorname{LOD}_{\mathrm{three-tier}}(q)=
\frac{
N_{\mathrm{loc}}+\sum_{r\notin O(q)}\widetilde N_r
+\sum_{r\in O(q)}
\left(\sum_{p\in S_r(q)}N_p+\widetilde N_{R_r(q)}\right)
}{
Z_{\mathrm{loc}}+\sum_{r\notin O(q)}\widetilde Z_r
+\sum_{r\in O(q)}
\left(\sum_{p\in S_r(q)}Z_p+\widetilde Z_{R_r(q)}\right)
},
\label{eq:recursive-lod}
\end{equation}
where an empty residual is omitted. Page summaries are an intermediate
routing level; unselected pages are not read exactly and are not
individually added to the final softmax. They are represented jointly by
the single residual summary.

\begin{tcolorbox}[colback=lodlight,colframe=lodblue,boxrule=0.6pt,arc=1.5pt,left=6pt,right=6pt,top=4pt,bottom=4pt]
\textbf{Frontier invariant.} Every original KV entry is represented exactly once at the active frontier: directly, or inside exactly one summary whose represented set is disjoint from all exact entries. Dense attention is recovered by refining the complete hierarchy to base KV entries. 
\end{tcolorbox}

\subsection{Why high-mass regions should be exact}

Write $\bar x_r=n_r^{-1}\sum_{i\in r}x_i$. Because $s(q,\cdot)$ is linear in $k$ after the model's native transformations, $s(q,\bar k_r)=\bar x_r$. The exact regional log-mass decomposes as
\begin{equation}
\log Z_r=\log n_r+\bar x_r+J_r,\qquad
J_r=\log\mathbb E_{i\in r}[e^{x_i}]-\mathbb E_{i\in r}[x_i]\ge 0.
\label{eq:jensen}
\end{equation}
For this population-only estimator, the summary is a Jensen lower bound on regional mass. It is exact when all regional logits are equal, and becomes conservative as within-region score variance grows. (These properties do not generally hold after adding the video key-cancellation correction.) Opening a large estimated-mass region removes an error term that has large leverage on the global denominator. This motivates routing by the coarse log-mass $s(q,\bar k_r)+\log n_r$, subject to an exact-work budget. The same Jensen lower bound underlies the centroid-based
attention estimation in RetroInfer \citep{Chen_2026_retroinfer}.

Mass alone is not the complete output-error objective. The regional numerator error is
\begin{equation}
N_r-\widetilde N_r=(Z_r-\widetilde Z_r)\bar v_r
 +\sum_{i\in r}e^{x_i}(v_i-\bar v_r).
\label{eq:value-error}
\end{equation}
The first term is the missing Jensen mass; the second is a score-value covariance. A region can have modest mass yet contain a decisive value, or have high mass but nearly constant values. We therefore use high estimated mass as a simple, hardware-friendly first criterion, not as a theorem that top mass is always the optimal route objective. 

In fact, in Video LoD we use a more complex objective that does take into account value variance as we found that it was helpful there.

\subsection{Asymptotic cost}
\label{subsec:asymptotic-cost}

Suppose a length-\(N\) history has \(M(N)\) semantic regions, an always-exact field of width \(W\), at most \(K\) routed regions, pages of capacity \(P\), and a refinement limit \(B\) on region population. Two-tier query work is \(O((M+W+KB)d)\). Recursive decode additionally scores at most \(K\lceil B/P\rceil\) page summaries and reads \(KP\) exact entries, giving \(O((M+W+K\lceil B/P\rceil+KP)d)\). Prefill fully refines its routed regions but remains bounded by the two-tier expression. We use \(M(N)=16\sqrt N\), \(B=1024\), \(K=8\), \(P=16\), and fixed \(W\), giving \(O(\sqrt N)\) work per query and \(O(N^{3/2})\) work over causal prefill, including state maintenance. The coarse state is sublinear under the square-root schedule, but this does not imply sublinear memory usage.


\section{Semantic LoD for Pretrained Language Models}
\label{sec:llm}

\subsection{Online semantic regions}

We replace a pretrained model's global softmax-attention layers without changing or fine-tuning its projections, normalization, positional encoding, output gating, output projection, or any other learned weight. LoD receives post-projection, post-position tensors. The first KV entry is kept separate as a protected sink. Recent KVs remain in an exact local BSWA \citep{hwang2024transformerfamfeedbackattentionworking} window. When a chunk ages out, its KV entries update a growable semantic state related to KVM \citep{goldstein2026keyvaluemeanstransformersexpandable} and OVQ  \citep{alonso2026onlinevectorquantizedattention}: some entries seed new state rows under the current capacity, while the remainder are assigned to existing regions. Each region stores a count and key/value sums. We adopt KVM’s scheduled append-and-merge organization, while retaining individual KV entries for refinement and maintaining unweighted counts and sums for population-corrected summaries.

Region construction is performed independently for each layer and KV head. Initial state entries form singleton regions. At each subsequent update, the growth schedule determines how many entries from the departing local block become new regions. For each departing key, we compute its maximum directional similarity to the existing region centroids; entries with the lowest maximum similarity seed the new regions. Seeds are selected together against the pre-update state. Each remaining entry is then assigned to its highest-scoring region among both existing regions and newly admitted seeds, using the architecture-dependent assignment geometry described below. After assignment, we accumulate counts, key sums, value sums, and constituent key-norm sums. Previously archived entries retain their region ownership as the centroids evolve.

After region ownership is known, each region's original KV entries are packed into fixed-size pages. Region-local ordinals are stable and preserve chronological order among entries assigned to the same region, but a page is not an arbitrary consecutive block of the physical cache and its members need not be adjacent in token position. Each region maintains its own page list and every page maintains count and key/value sums, enabling page-level query routing without losing the original KV pairs.

The reference implementation processes prefill in blocks of at most \(16{,}384\) query tokens. The first block, and therefore any prompt that fits within one block, is evaluated with exact causal attention. For longer prompts, each subsequent block uses LoD for the earlier remote prefix while retaining the current block and up to 256 immediately preceding KV entries exactly. Thus, a full later block has a maximum exact local field of \(16{,}384+256=16{,}640\) KV entries; a partial block uses only its actual length plus the available lookback. During decode, the implementation retains up to 512 recent KV entries exactly and incorporates older entries into the semantic state in 256-token updates. The remaining reference settings are a minimum of 256 state rows, growth factor 16 such that the region count grows as \(16N^{1/2}\), eight routed regions, 16-entry pages, the use of the top-2 pages in three-tier mode, and a refinement cap of B = 1024 entries per region (Section \ref{subsec:asymptotic-cost}); regions above the cap are never opened and remain count-corrected coarse summaries. Appendix \ref{subsec:cap-ablation} ablates this cap.

\subsection{Architecture-aware state geometry}

Naively assigning a KV entry to the state centroid with the largest raw dot product would deliver inconsistent results across model families. Averaging keys changes centroid length through both genuine token scale and directional cancellation. Whether that length is meaningful depends on the model's attention normalization.

For models without explicit key normalization, we do directional assignment to centroids. Writing \(u(x)=x/\operatorname{rms}(x)\), the score \(u(k)^\top u(c)/d=\cos(k,c)\) is used for assignment and farthest-entry admission; stored key/value sums remain unnormalized. Thus clustering removes token length and centroid-resultant scale without changing final attention logits.

When the attention module explicitly normalizes each key before a fixed learned gain, token-dependent radial scale has already been removed. In that case, the centroid resultant length is a calibrated measure of whether one direction represents the region. We track
\begin{equation}
\rho_r=\frac{\operatorname{rms}(\bar k_r)}{n_r^{-1}\sum_{i\in r}\operatorname{rms}(k_i)}
\label{eq:coherence}
\end{equation}
and use coherence-aware assignment proportional to $\cos(k,\bar k_r)\rho_r$. The resulting policy is layer-local and implicitly specified by the model's attention choices:
\begin{enumerate}
  \item if the native attention explicitly normalizes $K$, use coherence-aware assignment;
  \item otherwise, use directional assignment.
\end{enumerate}

Routing and state construction are separate. The canonical route logit remains the population-corrected coarse mass in Equation~\ref{eq:coarse-region}. For architectures without explicit QK normalization, raw query magnitude changes the relative strength of $q^\top\bar k_r$ and $\log n_r$. We therefore rank by query direction,
\begin{equation}
\operatorname{route}_r(q)=\beta\frac{q^\top\bar k_r}{\operatorname{rms}(q)}+\log n_r,
\label{eq:query-route}
\end{equation}
where $\beta$ is the model's native QK scale, while leaving the actual coarse attention logit unchanged. This correction affects which regions are opened, not how closed-region mass is normalized.

\subsection{Cache and kernel implementation}

The cache owns four objects per replaced layer: the exact local field, coarse state, region ownership metadata, and the archive of original KV entries organized into pages. 
Our optimized recursive path computes closed-region summaries plus local attention, selects up to two pages within each routed region, adds a disjoint residual summary for the rest of that region, computes exact attention over the selected pages, and merges the branches using their LSEs. This is algebraically equivalent to one softmax over Equation~\ref{eq:recursive-lod}.

\paragraph{Page-mean-relative INT4 pages} 
Quantization is applied only after semantic ownership is known. For each key or value vector $x_j$ in a centroid-owned page $p$, the archive stores a page mean and a signed four-bit residual,
\begin{equation}
\hat x_j=\bar x_p+s_{p,g}\,Q_4\!\left((x_{j,g}-\bar x_{p,g})/s_{p,g}\right),
\end{equation}
with four-channel groups and signed codes in $[-7,7]$. Scales are initialized from the residual range and the release uses an L2 scale refinement. Mean removal narrows the coded range; semantic ownership gives an additional reason for \emph{key} residuals to be small, because the keys were assigned for proximity to the same centroid. We do not assume the same geometric guarantee for values.

Three-tier decode makes this compression cheap to consume. Up to two 16-entry pages per routed centroid are reconstructed; the rest of history participates through centroid or residual summaries. Exact-page dequantization is therefore $O(KP)$ with $K=8$ and $P=16$, rather than $O(N)$. The LoD cache is authoritative: remote semantic leaves replace, rather than shadow, a second chronological full-KV cache. This interaction between semantic ownership, low-bit residuals, and a small exact frontier is a capacity advantage beyond attention arithmetic alone.

\subsection{Prefill-decode asymmetry}
Prefill deliberately differs across two and three-tier modes. For all modes, up to eight routed centroids containing at most 1,024 leaves are fully refined during prefill, even when the archive is three-tier. Large prefill kernels can process that regular selected set efficiently, while single-page recursion is most valuable for bandwidth-bound autoregressive decode. 

We update the region list only once every 16k tokens during prefill, while we update it every 256 tokens during decode. This is a speed optimization that allows us to process prefill tokens efficiently, and allows us to defer most LoD operations until the 16k+ regime where it tends to overcome its extra constant time costs to overtake full attention.

\section{LLM Experiments}
\label{sec:experiments}

We evaluate our optimized LLM LoD implementation on Qwen3.8-27B-FP8 \citep{qwen38} and K2-Horizon-32B-FP8 \citep{k2horizon2026} on vLLM \citep{kwon2023efficient} 0.27.1 using AMD MI325X GPUs. We report ProLong \citep{gao2025prolong} prompt loss, LongBench v2 \citep{bai2025longbenchv2deeperunderstanding}, RULER \citep{hsieh2024ruler}, and matched ProLong speed sweeps versus full attention. Appendix~\ref{app:results} gives the complete per-length results, and additional INT4 memory consumption experiments.

\subsection{LLM Prolong perplexity}

We evaluate all three LoD modes versus full attention on eight 64k token documents from the Prolong dataset. Perplexity stays within 0.26\% of full attention across all models and methods.

\begin{table}[h]
\centering
\caption{Perplexity across eight 65,536-token ProLong documents. Parentheses show the relative change from full attention.}
\label{tab:prolong-perplexity}
\begin{tabular}{lrrrr}
\toprule
Model & Full attention & Two-tier BF16 & Three-tier BF16 & Three-tier INT4 \\
\midrule
Qwen3.8-27B
& 1.557
& 1.561 (+0.228\%)
& 1.561 (+0.216\%)
& 1.561 (+0.255\%) \\
K2-Horizon-32B
& 1.642
& 1.643 (+0.092\%)
& 1.643 (+0.095\%)
& 1.644 (+0.112\%) \\
\bottomrule
\end{tabular}
\end{table}
\subsection{LongBench v2 performance}

We test Qwen and K2 Horizon on the full 503 example set of LongBench v2 \citep{bai2025longbenchv2deeperunderstanding}. We disable model thinking, constrain the answer to A/B/C/D, and cap input at 131,072 tokens by retaining the first and last halves, causing 205 Qwen and 181 K2 prompts to be truncated. We observe comparable performance using LoD versus full attention.

\begin{table}[h]
\centering
\caption{LongBench v2}
\label{tab:longbench}
\begin{tabular}{lrrrr}
\toprule
Model & Full attn & Two-tier BF16 $\uparrow$ & Three-tier BF16 $\uparrow$ & Three-tier INT4 $\uparrow$ \\
\midrule
Qwen3.8-27B & 52.09\% & 52.09\% & 52.68\% & 52.68\% \\
K2-Horizon-32B & 41.75\% & 43.94\% & 43.74\% & 41.55\% \\
\bottomrule
\end{tabular}
\end{table}

\subsection{RULER performance}

We evaluate LoD on RULER \citep{hsieh2024ruler} using LM Eval Harness \citep{eval-harness} at 64k context length in two-tier mode, and find similar aggregate results to full attention: Qwen 94.39 LoD/96.17 full, and K2 Horizon 92.04 LoD/93.06 full. Individual regressions concentrate in NIAH Multikey 2/3 and QA: both models decline on HotpotQA and SQuAD QA, while Qwen alone declines on frequent-words extraction. For full results by category please see Table~\ref{tab:ruler} in Appendix~\ref{app:results}.

\subsection{LLM Prefill and Decode Timings}

We evaluate prefill and decode timing using full LoD across all modes at different tensor parallelism and batch sizes. The prefilled source documents are 64k+ token Prolong documents, with multiple appended to reach 128k when necessary. Decode latency is calculated over 1,024 timed post-first-token steps in order to properly reflect amortized state update costs. We perform prefill first and time it separately from the decode phase. To estimate attention-only timing we subtract the time of a run of the full model with attention replaced by a no-op to avoid disturbing cudagraph optimizations. For results, please see Figure \ref{fig:attention-timings-qwen} below, and Figures \ref{fig:end-to-end-timings-qwen}, \ref{fig:attention-timings-k2-horizon}, and \ref{fig:end-to-end-timings-k2-horizon} in Appendix~\ref{app:results}.

\begin{figure}[H]
    \centering
    \includegraphics[width=1\linewidth]{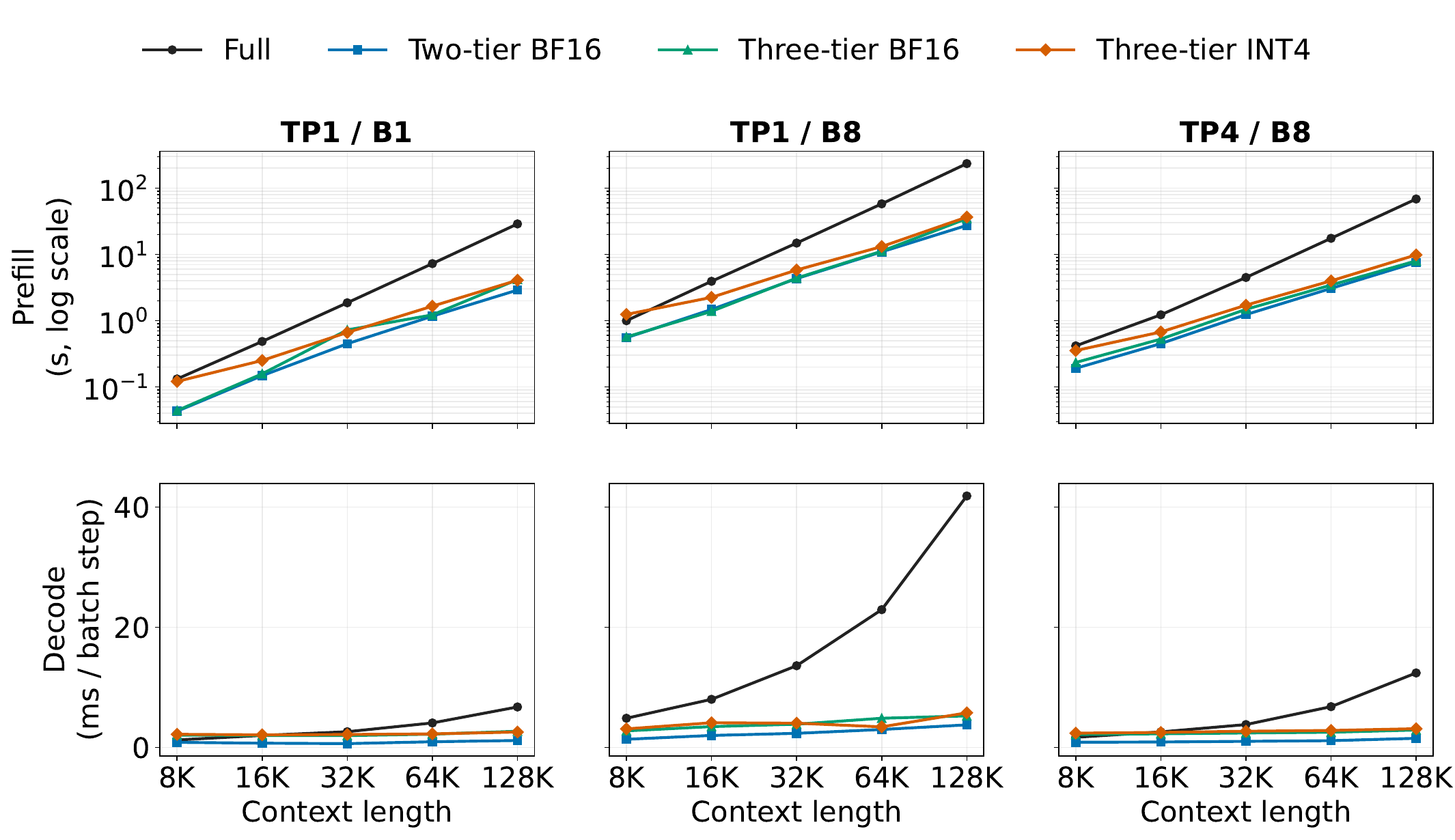}
    \caption{Qwen3.8-27B attention prefill and decode timings}
    \label{fig:attention-timings-qwen}
\end{figure}

Prefill and decode attention speedups range from 4x to over 13x at 128k token context length on Qwen. Interestingly, the results are more muted for K2 Horizon. We theorize that this is due to differences in head size, GQA ratio, and head count: LoD must do routing and top-8 selection separately for 64 query heads on K2 Horizon versus only 24 for Qwen. With small head-size and more heads, K2's attention is more parallelizable and efficient to compute, so LoD's fixed costs cause speedups to appear in longer context regimes. We may need to optimize the LoD implementation for K2 Horizon in a different manner to unlock further improvement.

We additionally evaluate Qwen with the seven-token \texttt{z-lab/Qwen3.8-27B-DFlash2} \citep{inco2026dflash2} drafter, and recursive three-tier BF16 LoD independently routing every speculative target position. With DFlash2 enabled we find LoD provides similar kinds of speed increases as it did for non-speculatively decoded Qwen. Please see Figure~\ref{fig:end-to-end-timings-qwen-dflash} in Appendix~\ref{app:results} for detailed measurements.

\section{Space-Time LoD for Video}
\label{sec:video}

Video LoD preserves the disjoint coverage principle but changes the region constructor and scoring formulas, adding a key-cancellation correction to closed-summary logits. We apply the two-tier method for simplicity. Our application to MiniMax-H3 \citep{chen2026h3worldturninglanguageunderstanding} receives an exact text prefix followed by audio and video tokens. Raster order is permuted into tile-major order so each 64-token page is a compact locality region. Audio pages are 64-tokens long and video pages are $4\times4\times4$ space-time blocks. Each query page is mapped to one KV page set.

The common component across LLM and video scoring is \(q^\top\bar{k}+\log n\). Our video scoring targets approximation error, while LLM LoD primarily targets attention mass. To achieve this, we add explicit query/key cancellation correction, a \(1.5\) mass exponent, and value variance. See Appendix~\ref{app:video-details} for details.

Similarly to the local window used in LLM LoD, we employ a local window akin to Sliding Tile Attention \citep{zhang2025fast} ("STA-3") for both audio and video. Video queries open a \(3\times3\times3\) neighborhood of video pages, while audio queries open their previous, current, and next audio pages. Temporal cross-modal neighborhoods and the final partial audio page are also mandatory exact routes. We keep full attention between text tokens and audio/video, as a fixed length text description does not scale longer as the resolution or clip length is increased. 

For each query page, a fused kernel scores every page summary, and uses a per-head threshold allocator to select approximately the top-k audio and video pages. One online softmax then covers the exact text prefix, exact KV entries of all selected pages, and one summary for every unselected page; a selected page's summary is disabled. 

The coefficient \(c\) sets an optional remote exact-promotion budget of \(cN^{3/2}\) query-key pairs. After fixed text and mandatory local work are accounted for, the allocator assigns each audio/video query an allowance \(A=\lfloor cN^{3/2}/N_{\mathrm{AV}}\rfloor\). A hard-cap allocator enforces this optional-promotion budget. For efficiency, we also implement a sampled-threshold allocator with cross-layer budget correction, which targets the same aggregate budget without strict per-layer enforcement. One interaction per closed remote page forms the mandatory coarse floor, and promoting a full 64-token page adds 63 interactions, which is exact for a full page and a conservative charge for a ragged optional page.

On an NVIDIA RTX PRO 6000 Blackwell Server Edition with MiniMax-H3 using FP4 weights but BF16 attention, at fixed 1280×768 resolution, increasing duration from 7.29 to 15.79 seconds raised dense denoising latency from 12.71 to 52.46 s/step (4.13x), while LoD c=16 rose from 4.29 to 10.59 s/step (2.47x). Consequently, LoD’s speedup over dense increased from 2.97x to 4.95x. Appendix~\ref{app:video-results} reports the timing table. We compare to dense attention and Sol Attention \citep{li2026solattnacceleratingvideogeneration} using VBench \citep{huang2023vbench}. We also run a custom frame-aligned comparison against the dense-attention reference, reporting the average cosine similarity between corresponding frames in DINO \citep{Caron_2021_ICCV} and CLIP \citep{pmlr-v139-radford21a} feature spaces. All tests are run against the same variety of prompts at c=16 and c=64, or equivalent amounts of Sol Attention. We find broadly similar results to Sol Attention in both speed and quality. Please see Appendix~\ref{app:video-results} for full Video LoD results.

\section{Related Work}

\paragraph{Semantic indexing and sparse retrieval.} Squeezed Attention clusters fixed-context keys offline and uses centroids to retrieve exact members \citep{hooper-etal-2025-squeezed}. Saap learns an asymmetric query-side index for semantically clustered keys \citep{mazaré2025inferencetimesparseattentionasymmetric}. Quest, InfLLM, and ClusterKV use query-aware pages, representative memory units, or semantic cache manipulation to retrieve a sparse exact set \citep{tang2024quest,xiao2024infllmtrainingfreelongcontextextrapolation,liu2025clusterkvmanipulatingllmkv}. These methods are central comparisons for routing and page layout. Their coarse representations generally act as indexes; unselected regions do not remain as low-resolution operands in the final softmax.

\paragraph{Compressed global context and exact refinement.} Native Sparse Attention combines a compressed global branch, selected blocks, and a local window \citep{yuan2025nativesparseattentionhardwarealigned}. KVM and OVQ build online compressed states but do not preserve a query-recoverable archive of original KV entries as part of the same operator \citep{goldstein2026keyvaluemeanstransformersexpandable,alonso2026onlinevectorquantizedattention}. RetroInfer \citep{Chen_2026_retroinfer} combines exact attention to a steady set of tokens and retrieved clusters with cluster-size-weighted centroid estimates for unretrieved clusters. Its wave index supports segmented clustering and incremental updates, while its wave buffer manages KV storage
and movement across GPU and CPU memory.
Double-P similarly combines exact attention to promoted
clusters with size-weighted summaries of unpromoted clusters
\citep{ni2026doublephierarchicaltoppsparse}. LoD shares that exact-or-summary structure. Its differentiating emphasis is an online growable semantic state for post-training conversion, exact local attention, region-owned recursive/quantized pages, architecture-aware state geometry, and a modality-independent frontier definition. We do not claim that mixing exact and approximate regions is unprecedented.

\paragraph{Video and diffusion attention.} VSA uses pooled locality tiles to select exact fine attention, but drops unselected tiles \citep{zhang2025faster}. PSA assigns multiple pooled resolutions to query-block pairs and includes population corrections, making it a direct multilevel analogue of LoD \citep{li2025psapyramidsparseattention}; unlike our current two-level video implementation, PSA can also prune its lowest-ranked blocks. PISA replaces keep-or-drop sparsity with exact critical blocks and a Taylor approximation for the remainder \citep{li2026pisapiecewisesparseattention}. SVG-EAR uses centroid compensation for skipped blocks and routes exact work by estimated approximation error \citep{zhou2026svgearparameterfreelinearcompensation}. Sol-Attn \citep{li2026solattnacceleratingvideogeneration} independently combines exact selected blocks with pooled K/V contributions for unselected blocks in a shared online softmax. Its principal distinctions are activation-dependent density and proxy reuse. These works strongly support the broader exact-or-approximate direction. Our video instance is simpler: one count-corrected mean summary per closed locality page, complete coverage, and a single exact-or-summary frontier shared with the LLM formulation.

\paragraph{Efficient exact attention.} FlashAttention reduces IO while preserving dense attention exactly \citep{NEURIPS2022_67d57c32}. LoD is complementary: it changes the represented field before an exact kernel evaluates each branch, then combines branch outputs by exact LSE renormalization.

\section{Limitations and Discussion}

\textbf{Systems trade-offs remain.} Region ownership, page pools, quantization metadata, routing scratch, and coarse state all consume memory. End-to-end gains depend on context length, attention share, batch shape, hardware, and model-specific optimization. Short video clips and short LLM contexts see little benefit. Kernel portability and interaction with continuous batching require further work.

\textbf{Video evaluation is limited in scale.} We evaluate four prompts, one seed, and two attention budgets; these results demonstrate cross-modal transfer and practical performance but are not population-level estimates of quality parity. We treat video as evidence that the resolution-frontier framework transfers, not as evidence that quality is maintained at a specific level of retained attention.

\section{Conclusion}

Level-of-Detail Attention replaces the binary choice of key value sparsity with a choice of region resolution instead. Count-corrected summaries retain one exact or approximate contribution for every key in the shared normalization. The two-tier form substitutes all original KV pairs for a selected region summary; the recursive three-tier form instead opens the top-2 pages and keeps the disjoint residual coarse. This offers a smooth choice, as refining the complete hierarchy exactly recovers dense attention. Online semantic regions make this a weight-preserving retrofit for long-context LLMs with subquadratic attention work under a square-root schedule. They also make low-bit entry storage natural: entries are compressed as residuals around coherent page means and reconstructed only when their page is opened, yielding over 50\% allocated-cache savings in the current 128K sets of experiments without needing a full-cache decompression pass. Space-time video pages show that the resolution-frontier framework does not depend on semantic clustering. Our Qwen3.8 and K2 Horizon results show that the systems advantage grows with context, and can result in large attention-subsystem speedups and smaller but significant end-to-end gains even versus a highly optimized vLLM implementation. By allowing attention to allocate resolution instead of ignoring unselected context, we can achieve subquadratic LLM attention scaling and deep KV compression, even without training.

\section{AI Usage Disclosure}

In this work, we used generative AI tools to formulate mathematical claims, propose and refine hypotheses, design and provide feedback on research methodology or experiments, implement methods, and map datasets.

We also used them to generate figures, suggest experimental parameters, create and edit software code and artifacts, create draft sections, search for information, and for general discussion across a broad swath of topics.

We have reviewed all AI-assisted work. We take responsibility for the final content of this work, including text, claims or artifacts produced with the aid of generative AI.

\bibliography{main}
\bibliographystyle{iclr2027_conference}

\newpage
\appendix

\section{Full LLM LoD Results}
\label{app:results}

\subsection{RULER}

We run the full 64K RULER benchmark using LM Eval Harness with chat templates on. The results are in Table~\ref{tab:ruler} below.

\begin{table}[H]
\centering
\caption{RULER}
\label{tab:ruler}
\begin{tabular}{lrrrr}
\toprule
Task & Full Attn $\uparrow$ & 2-tier LoD $\uparrow$ & 3-tier BF16 $\uparrow$ & 3-tier INT4 $\uparrow$ \\
\midrule
Qwen3.8-27B-FP8 & & & \\
\midrule
NIAH single 1 & 100.00 & 100.00 & 100.00 & 100.00  \\
NIAH single 2 & 100.00 & 99.60 & 99.80 & 99.60 \\
NIAH single 3 & 100.00 & 99.80 & 99.60 & 99.60 \\
NIAH multikey 1 & 100.00 & 99.00 & 100.00 & 99.80 \\
NIAH multikey 2 & 100.00 & 96.20 & 94.40 & 95.20 \\
NIAH multikey 3 & 100.00 & 92.60 & 88.80 & 86.80 \\
NIAH multiquery & 100.00 & 99.90 & 99.85 & 99.80 \\
NIAH multivalue & 100.00 & 99.15 & 97.50 & 97.45 \\
Common-words extraction & 99.98 & 99.90 & 99.96 & 100.00 \\
Frequent-words extraction & 99.40 & 98.87 & 98.47 & 98.33 \\
HotpotQA & 72.00 & 67.20 & 65.60 & 65.60 \\
SQuAD QA & 78.85 & 74.88 & 72.53 & 72.33 \\
Variable tracking & 100.00 & 99.96 &  99.96 & 99.96\\
Mean over all 13 tasks & 96.17 & 94.39 & 93.57 & 93.42 \\
\midrule
\midrule
K2-Horizon-32B-FP8 & & \\
\midrule
NIAH single 1 & 100.00 & 100.00 & 100.00 & 100.00 \\
NIAH single 2 & 100.00 & 100.00 & 100.00 & 100.00 \\
NIAH single 3 & 100.00 & 100.00 & 100.00 & 100.00 \\
NIAH multikey 1 & 100.00 & 99.60 & 99.60 & 99.40 \\
NIAH multikey 2 & 99.00 & 93.00 & 80.60 & 78.60 \\
NIAH multikey 3 & 100.00 & 98.20 & 79.80 & 80.80 \\
NIAH multiquery & 100.00 & 100.00 &  99.95 & 100.00 \\
NIAH multivalue & 97.70 & 95.95 & 96.20 & 94.95 \\
Common-words extraction & 92.10 & 94.90 & 94.86 & 94.68 \\
Frequent-words extraction & 85.33 & 85.40 & 85.40 & 84.73 \\
HotpotQA & 60.40 & 57.40 & 57.00 & 56.20 \\
SQuAD QA & 75.30 & 72.08 & 71.37 & 68.07 \\
Variable tracking & 100.00 & 100.00 & 100.00 & 100.00 \\
Mean over all 13 tasks & 93.06 & 92.04 & 89.60 & 89.03 \\
\bottomrule
\end{tabular}
\end{table}

\subsection{LLM Prefill and Decode Timings}

\begin{figure}[H]
    \centering
    \includegraphics[width=1\linewidth]{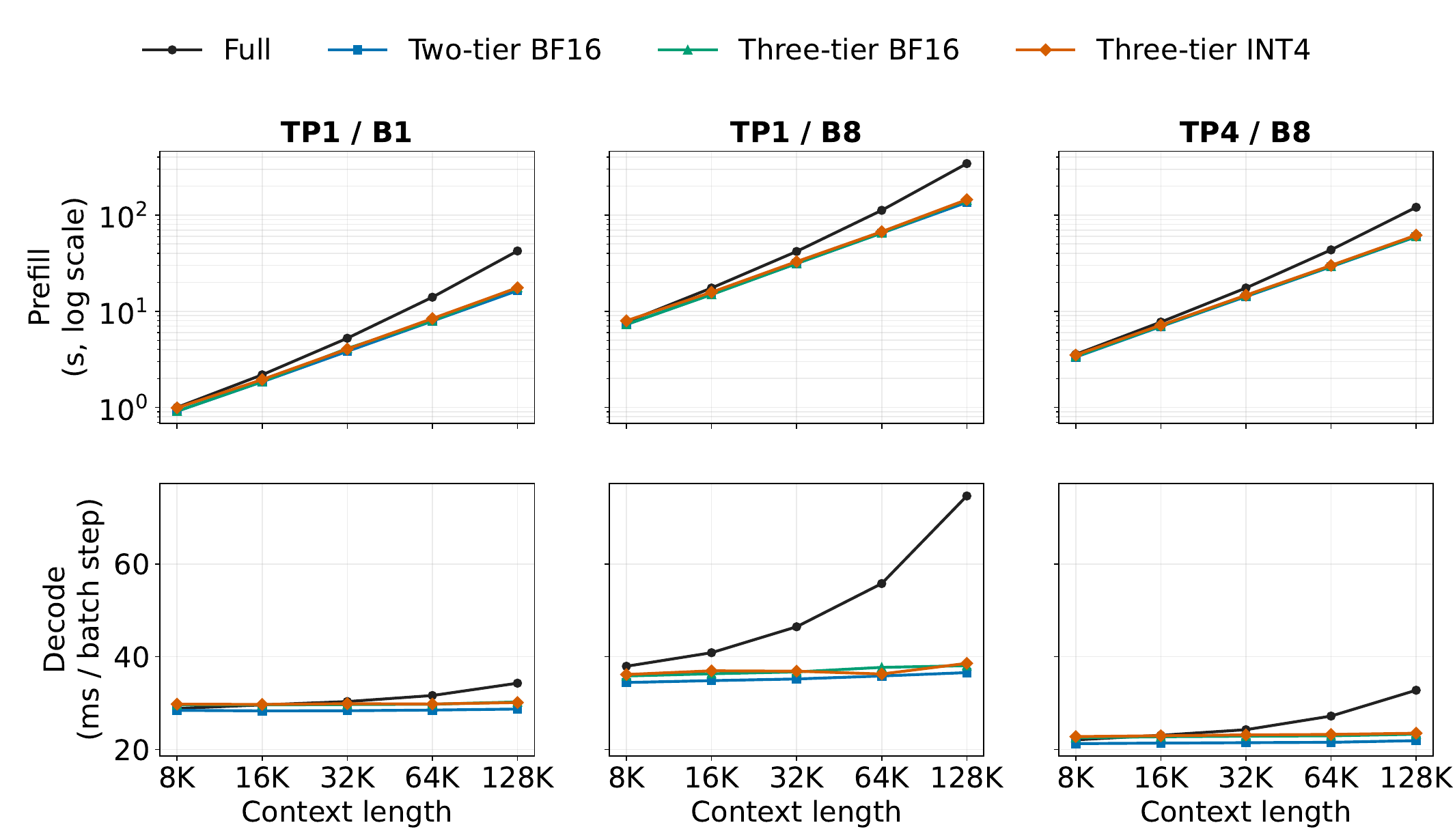}
    \caption{Qwen3.8-27B end-to-end prefill and decode timings}
    \label{fig:end-to-end-timings-qwen}
\end{figure}

\begin{figure}[H]
    \centering
    \includegraphics[width=1\linewidth]{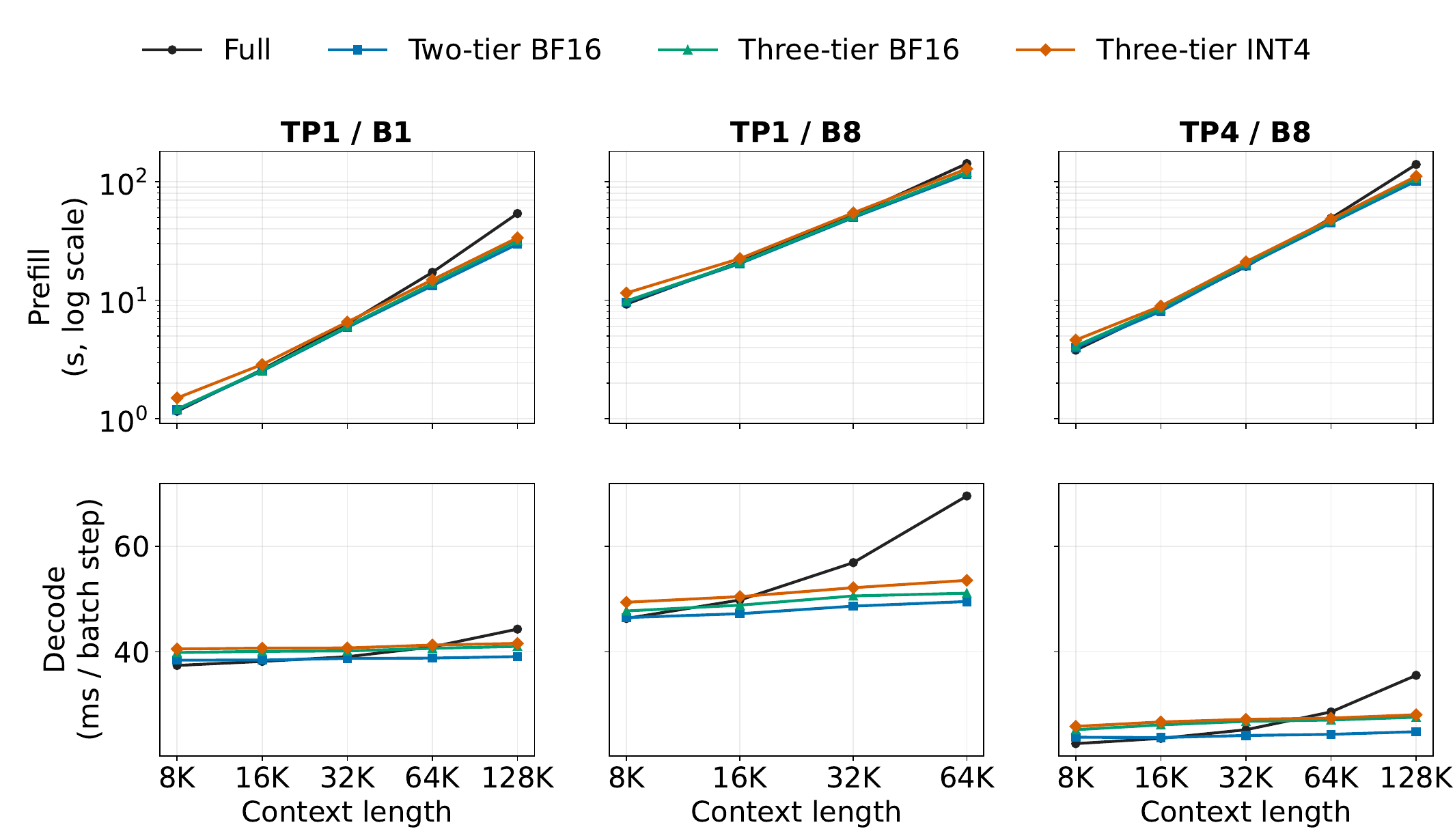}
    \caption{K2-Horizon-32B-FP8 end-to-end prefill and decode timings}
    \label{fig:end-to-end-timings-k2-horizon}
\end{figure}

\begin{figure}[H]
    \centering
    \includegraphics[width=1\linewidth]{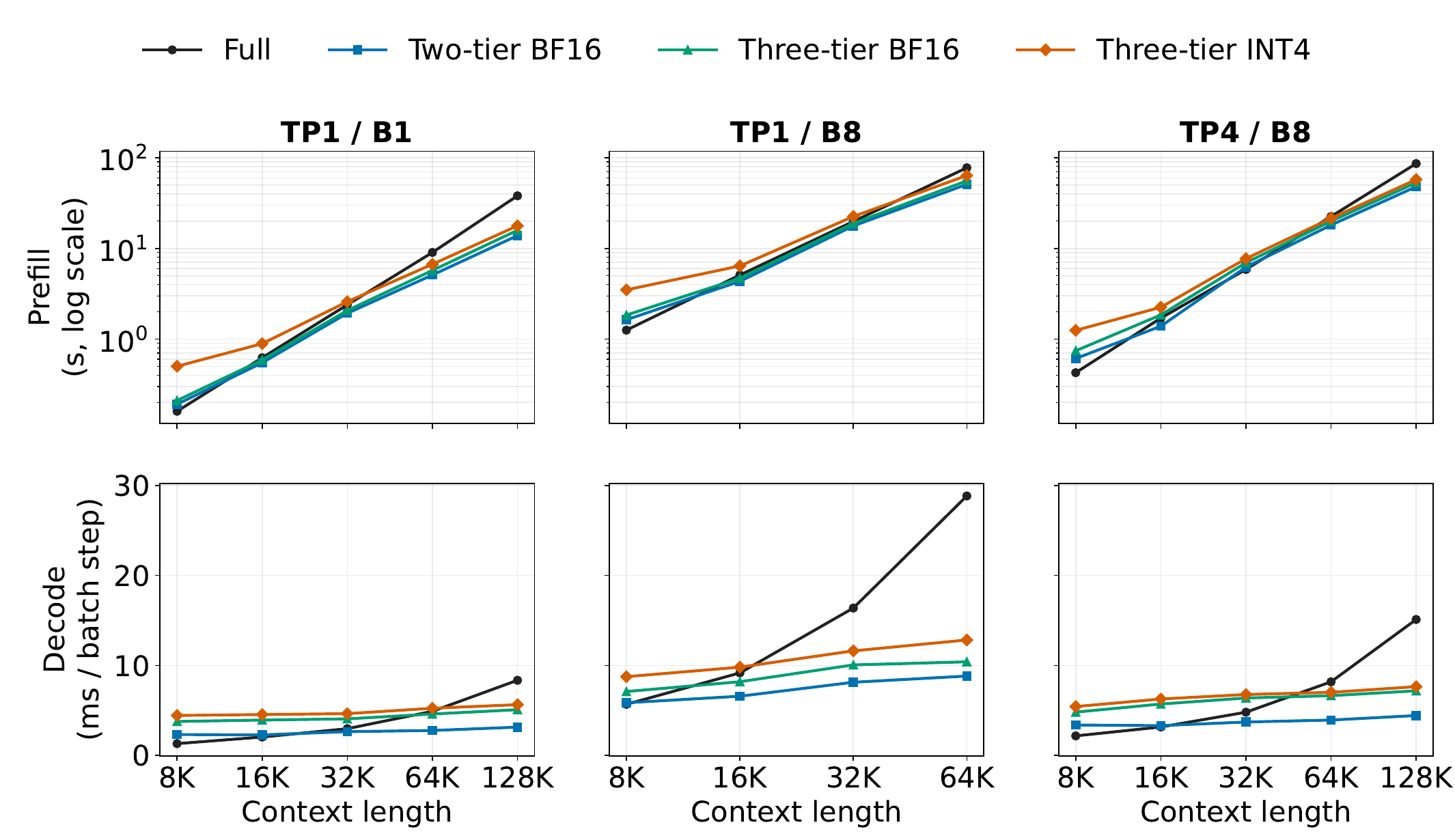}
    \caption{K2-Horizon-32B-FP8 attention prefill and decode timings}
    \label{fig:attention-timings-k2-horizon}
\end{figure}

\subsection{Qwen3.8-27B: recursive LoD with DFlash2}

End-to-end decode depends on DFlash2 acceptance, so we additionally provide complete target-verifier cycle timing as well as the average number of tokens emitted per speculative verification cycle.

\begin{figure}[H]
    \centering
    \includegraphics[width=1\linewidth]{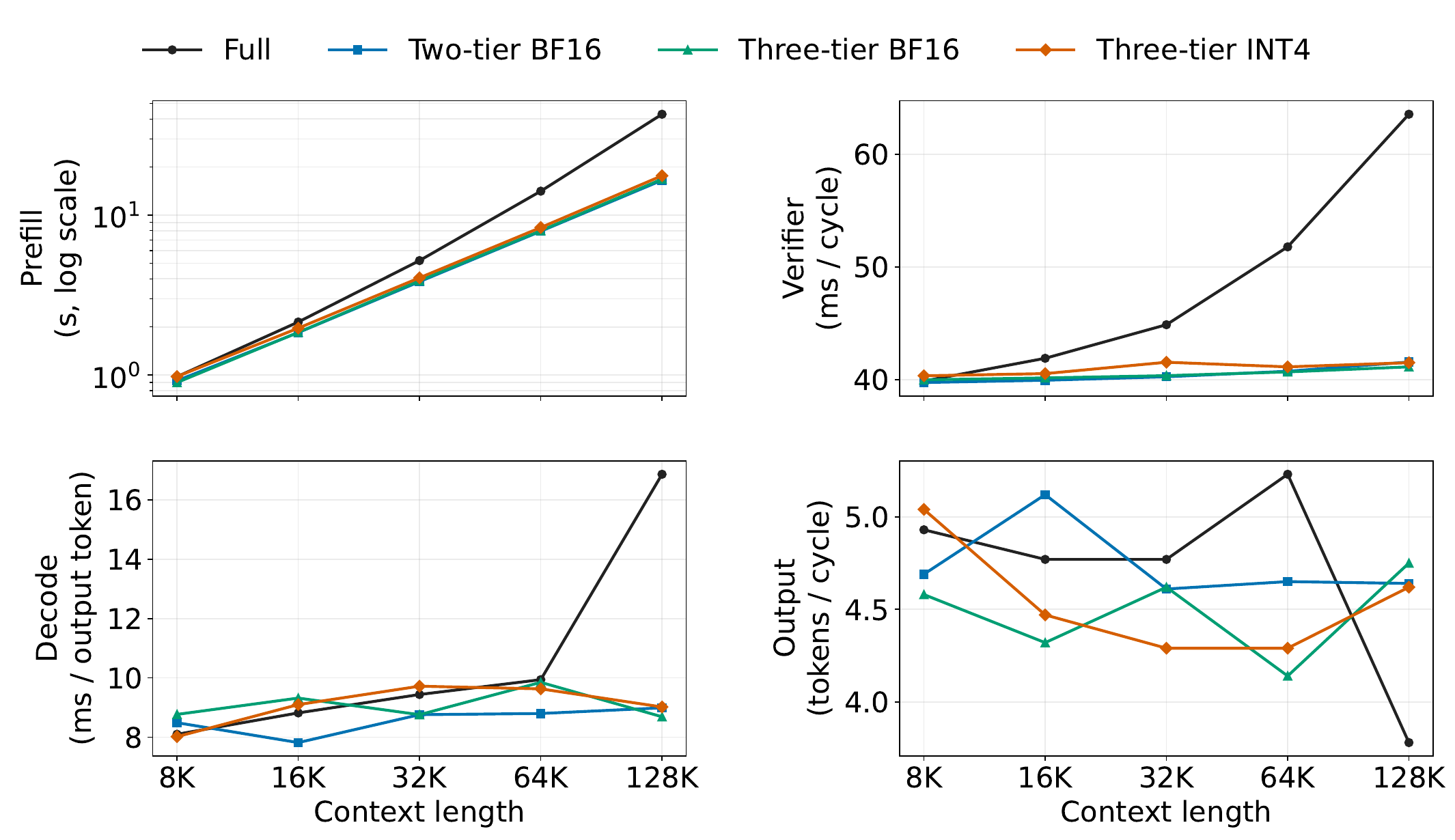}
    \caption{Qwen3.8-27B-DFlash2 end-to-end prefill, decode, speculative cycle wall time, and pooled mean output timings. Measured using Tensor Parallelism 1, Batch 1.}
    \label{fig:end-to-end-timings-qwen-dflash}
\end{figure}

\subsection{INT4 Memory Usage}

We evaluate cache memory usage for both Qwen and K2 in three-tier INT4 mode versus full attention. Results are shown in Table~\ref{tab:int4-ram}. With no overhead the theoretical maximum savings is 75\%, and future work may be able to approach that by optimizing storage methods for the LoD regions and other overhead.

\begin{table}[h]
\centering
\caption{Three-tier INT4 cache memory usage vs. full attention. Persistent attention-cache capacity allocation for one request, with configured capacity equal to the listed context. LoD includes summary, scale, and index storage; both LoD and Full exclude weights, workspaces, and unchanged recurrent state. BF16 payload is calculated from geometry; LoD allocation is measured.}
\label{tab:int4-ram}
\begin{tabular}{lrrrr}
\toprule
Model & Context & Full BF16 K/V & Three-tier INT4 & Reduction $\uparrow$ \\
\midrule
Qwen3.8-27B & \\
& 8K & 0.500 GiB & 0.430 GiB & 13.9\% \\
& 16K & 1.000 GiB & 0.685 GiB & 31.5\% \\
& 32K & 2.000 GiB & 1.103 GiB & 44.9\% \\
& 64K & 4.000 GiB & 1.925 GiB & 51.9\% \\
& 128K & 8.000 GiB & 3.413 GiB & 57.3\% \\

K2-Horizon-32B & \\

& 8K & 2.000 GiB & 2.207 GiB & -10.3\% \\
& 16K & 4.000 GiB & 3.504 GiB & 12.4\% \\
& 32K & 8.000 GiB & 5.460 GiB & 31.7\% \\
& 64K & 16.000 GiB & 9.145 GiB & 42.8\% \\
& 128K & 32.000 GiB & 15.680 GiB & 51.0\% \\
\bottomrule
\end{tabular}
\end{table}

At 128K, K2 Horizon’s 15.463 GiB of unique three-tier INT4 tensor payload (15.680 GiB allocated) breaks down as shown in Table~\ref{tab:k2-int4-ram-breakdown}.

\begin{table}[h]
\centering
\caption{K2 Horizon 128K three-tier INT4 cache memory usage breakdown}
\label{tab:k2-int4-ram-breakdown}
\begin{tabular}{lrr}
\toprule
Component & GiB & Share \\
\midrule
Packed 4-bit leaf K/V & 8.016 & 51.8\% \\
Quantized page summaries & 1.721 & 11.1\% \\
Page-summary scales & 0.860 & 5.6\% \\
Leaf scales & 0.860 & 5.6\% \\
Centroid sum K/V & 1.438 & 9.3\% \\
Attention-ready centroid/local arena & 1.625 & 10.5\% \\
Inline page directory & 0.180 & 1.2\% \\
Page indices & 0.430 & 2.8\% \\
Overflow hash & 0.250 & 1.6\% \\
Other persistent tensors & 0.083 & 0.5\% \\
\bottomrule
\end{tabular}
\end{table}

\subsection{Compact Cap Ablation}
\label{subsec:cap-ablation}

Table~\ref{tab:cap-ablation} compares capped and uncapped two-tier LoD with all other settings fixed.

\begin{table}[h]
\centering
\caption{Compact cap two-tier ablation study}
\label{tab:cap-ablation}
\begin{tabular}{llrrr}
\toprule
Metric & Model & Unbounded & Cap 1024 & Change \\
\midrule
\midrule
Prolong \\
& Qwen3.8-27B-FP8 & 1.560810 & 1.560940 & +0.0084\% \\
& K2-Horizon-32B-FP8 & 1.643203 & 1.643435 & +0.0141\% \\
\midrule
\midrule
Longbench v2 \\
& Qwen3.8-27B-FP8 & 53.88\% & 52.09\% & -1.79 pp \\
& K2-Horizon-32B-FP8 & 41.55\% & 43.94\% & +2.39 pp \\
\bottomrule
\end{tabular}
\end{table}

\section{Video LoD Details}
\label{app:video-details}

\subsection{Scoring during Routing}

Video LoD constructs regions geometrically, but uses query-key similarity to
decide which key pages should be represented exactly. For each attention head,
let \(g\) denote a query block containing \(n_g\leq 64\) valid query vectors,
and let \(p\) denote a key page containing \(n_p\leq 64\) valid key-value
vectors. Padding is excluded from both counts. Define the block and page means
as
\begin{equation}
\bar q_g=\frac{1}{n_g}\sum_{i\in g}q_i,
\qquad
\bar k_p=\frac{1}{n_p}\sum_{j\in p}k_j,
\qquad
\bar v_p=\frac{1}{n_p}\sum_{j\in p}v_j.
\label{eq:video-means}
\end{equation}
Here \(q_i,k_j,v_j\in\mathbb R^{128}\) are the transformed vectors supplied to
attention. We suppress the batch and attention-head indices; all quantities
below are computed independently for each batch item and head. The mean query
\(\bar q_g\) is used only as a shared routing proxy for the query block. Exact
attention still evaluates the individual query vectors.

Averaging vectors can shorten their norms when differently directed components
cancel. To distinguish directional cancellation from genuinely small
constituent vectors, we define the norm-restoration factors
\begin{equation}
r_q=
\frac{n_g^{-1}\sum_{i\in g}\lVert q_i\rVert_2}
     {\max\!\left(\lVert\bar q_g\rVert_2,\epsilon_{\mathrm{norm}}\right)},
\qquad
r_k=
\frac{
\max\!\left(
n_p^{-1}\sum_{j\in p}\lVert k_j\rVert_2,
\epsilon_{\mathrm{norm}}
\right)}
{\max\!\left(\lVert\bar k_p\rVert_2,\epsilon_{\mathrm{norm}}\right)},
\label{eq:video-cancellation}
\end{equation}
where \(\epsilon_{\mathrm{norm}}=10^{-12}\). Except when the denominator is
clamped, \(r_q\bar q_g\) and \(r_k\bar k_p\) retain the directions of the mean
vectors while restoring their norms to the average norms of their constituent
vectors.

We define the cancellation-corrected coarse log-mass proxy
\begin{equation}
M(g,p)
=
\frac{(r_q\bar q_g)^\top(r_k\bar k_p)}{\sqrt{128}}
+
\log(n_p r_k).
\label{eq:video-mass-proxy}
\end{equation}
The first term is the corrected similarity between the query-block and key-page
representatives. The population term \(\log n_p\) accounts for the number of
keys represented by the page, while the additional \(\log r_k\) incorporates
the key cancellation correction into its effective coarse mass. This quantity
is a heuristic proxy for the aggregate block-to-page attention mass; it is not
the exact log-sum-exp of all constituent query-key logits. \(\log r_k\) is also included in the final closed-page bias; \(r_q\) and multiplication of the routing dot product by \(r_k\) are routing-only.

Attention mass alone does not determine the error introduced by replacing a
page with its mean value. We therefore measure the page's value dispersion
using the trace of its population covariance:
\begin{equation}
\operatorname{Var}(V_p)
=
\frac{1}{n_p}
\sum_{j\in p}
\left\lVert v_j-\bar v_p\right\rVert_2^2
=
\sum_{d=1}^{128}
\left[
\frac{1}{n_p}
\sum_{j\in p}
\left(v_{j,d}-\bar v_{p,d}\right)^2
\right].
\label{eq:video-value-variance}
\end{equation}
Thus \(\operatorname{Var}(V_p)\) is the sum of the channelwise population
variances, not an unbiased sample variance. It is computed separately for each
attention head. A page whose values are nearly constant can be represented
accurately by its mean, whereas a page with heterogeneous values has greater
potential to benefit from exact refinement.

The final routing priority is
\begin{equation}
S_{\mathrm{video}}(g,p)
=
1.5\,M(g,p)
+
\log\!\left(
\max\!\left(\operatorname{Var}(V_p),\epsilon_{\mathrm{var}}\right)
\right),
\label{eq:video-routing-score}
\end{equation}
where
\(\epsilon_{\mathrm{var}}=1.17549435\times10^{-38}\), the smallest positive
normal FP32 value. Equivalently, up to a monotonic logarithm, pages are ranked
by
\begin{equation}
\widehat{\operatorname{mass}}(g,p)^{1.5}
\max\!\left(\operatorname{Var}(V_p),\epsilon_{\mathrm{var}}\right),
\qquad
\widehat{\operatorname{mass}}(g,p)=e^{M(g,p)}.
\end{equation}
This score is a hardware-friendly heuristic for the benefit of replacing a
coarse page summary with its exact keys and values; it is not claimed to be the
complete query-conditioned output error.

The implementation stores the query and key means in BF16 and accumulates the
norm corrections and value variance in FP32. It evaluates the equivalent score
using base-two logarithms and clamps small denominators and variances as shown
above. Changing the logarithm base does not alter the page ordering when all
terms are converted consistently.




\subsection{Quality coefficient}

We do not specify the \(k\) used for our desired top-k directly. We derive it from the attention-pair budget set by quality coefficient \(c\).

For each 64-query audio/video block:

1. We first install mandatory exact pages. This includes video STA3, audio STA3, all temporally aligned cross-modal pages, and the final partial audio page. These do not consume the routed promotion budget.

2. We next represent every remaining remote page coarsely. Each closed 64-key page initially costs one query–centroid interaction.

3. If a query block has \(R_g\) remote pages, its coarse floor costs \(R_g\) entries. Promoting one page from its centroid to all 64 keys adds exactly \(63\) entries. Therefore,

\[
k=\left\lfloor\frac{c\sqrt{N_{\mathrm{AV}}}}{63}\right\rfloor
\]

where $N_{\mathrm{AV}}$ is the number of audio and video tokens.

4. We now have $k$ that we can use with a hard-cap allocator by sorting the pages by their scores and promoting the top-k. For efficiency, we also implement a sampled-threshold allocator with cross-layer budget correction: it estimates a score cutoff from 4,096 deterministic optional query-page samples and uses cross-layer feedback to match the aggregate promotion target, which is \(\sum_g \min(k,R_g),\). Consequently, the number of promoted pages may vary between query blocks. Any pages whose corrected mass-plus-value-variance score lies above the threshold are promoted to full detail. We commonly experienced around a 5\% slowdown in denoising speed when using the hard-cap allocator.

\section{Video LoD Results}
\label{app:video-results}

We use the NVFP4 quantized weights for MiniMax-H3 and compare LoD outputs with Sol and dense attention at the same settings. We use BF16/CuTe SM120 NVLabs Sana sol-engine branch commit 8e0db4fa562d727ea28b8d63015c196db7d97cae. All prompts are sampled at seed 12345, 1280×768 resolution, 175 frames unless otherwise specified, 50 diffusion steps except Boat, which is seed 12345, 1024x768 resolution, 311 frames, and 20 diffusion steps. We set Sol's $\tau$ variable to ensure approximately the same amount of attention is used across LoD and Sol models, based on the LoD $c$ setting. We set Sol to use BF16 QK, PV, and coarse attention with FP32 accumulation. We use no FBC, dense-start steps, or previous-step statistics. We set token\_aug=0, diagonal thresholding.
Full text attention and sparse audio. The Starship, Dancer, and Mechanics prompts come from Nvidia's Sol Engine for MiniMax-H3 website \url{https://nvlabs.github.io/Sana/Sol-Engine/H3/} 
 
Prompts:

\begin{videoprompt}{Starship}
Cinematic push-in on a starship bridge: a captain in a high-collared navy tunic stands silhouetted at the observation window as a dreadnought armada charges its hyperdrives. A blinding flash, the bridge shudders, and the fleet is gone.
\end{videoprompt}

\begin{videoprompt}{Dancer}
A flamenco dancer spins fast on a wooden stage under a single warm spotlight, her red skirt flaring wide, heels striking the boards in sharp rapid bursts, a guitar driving underneath and hands clapping on the offbeat, camera circling with her.   
\end{videoprompt}

\begin{videoprompt}{Mechanics}
Two mechanics in a garage at night lean over an open engine bay. The older one wipes his hands and says ``It's not the pump.'' The younger one answers ``Then what is it?'' A radio murmurs in the corner, a wrench clatters onto the concrete, fluorescent tubes buzz overhead.
\end{videoprompt}

\begin{videoprompt}{Boat}
integrated\_multimodal\_description: [Shot 1] A single continuous live-action shot of a small red wooden sailboat floating on a calm pond in a sunlit garden. The camera is stationary at water level, looking across the pond. The boat has a cream triangular sail and a dark wooden mast. It slowly drifts from left to right throughout the shot. Small concentric ripples spread from its hull. Reflections of green willow leaves shimmer gently on the water. The red paint, wood grain, fabric sail and ripples remain sharply visible. Soft natural afternoon sunlight, realistic colors and motion, medium close-up. No people, lettering, cuts or camera movement.

overall\_soundscape: Quiet water gently lapping against the small wooden hull, a soft breeze rustling distant willow leaves, and a few faint bird chirps. No speech.

non\_diegetic\_music: None.
\end{videoprompt}

\begin{figure}
    \centering
    \includegraphics[width=1\linewidth]{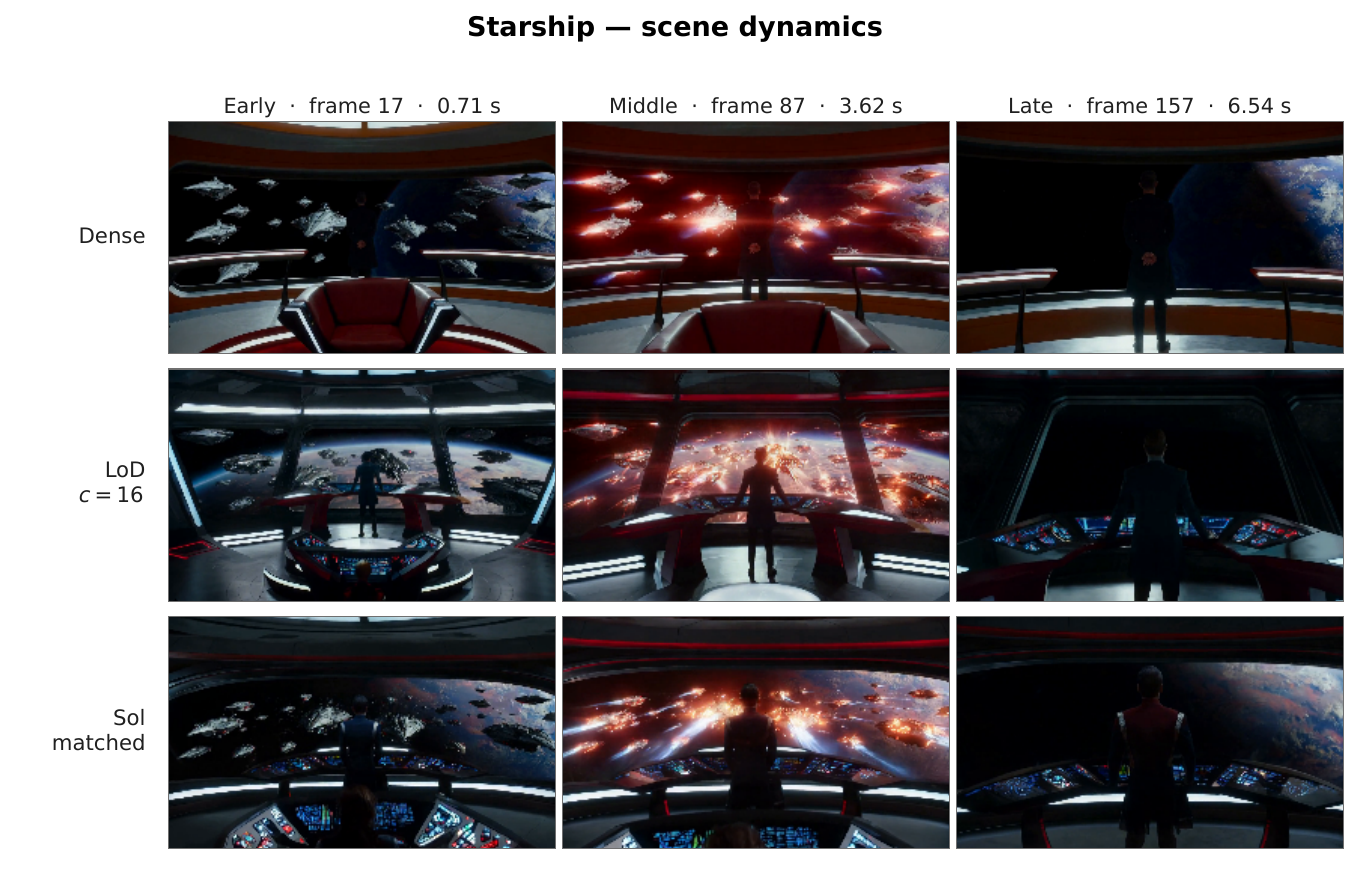}
    \caption{Qualitative comparison on the Starship prompt.
Columns show aligned frames at 10\%, 50\%, and 90\% of the video; rows compare
dense BF16 attention, Video LoD at coefficient $c=16$, and pair-matched BF16
Sol attention. Video LoD evaluates 12.2987\% of dense pair-equivalent attention,
compared with 12.2948\% for Sol.}
\end{figure}

\begin{figure}
    \centering
    \includegraphics[width=1\linewidth]{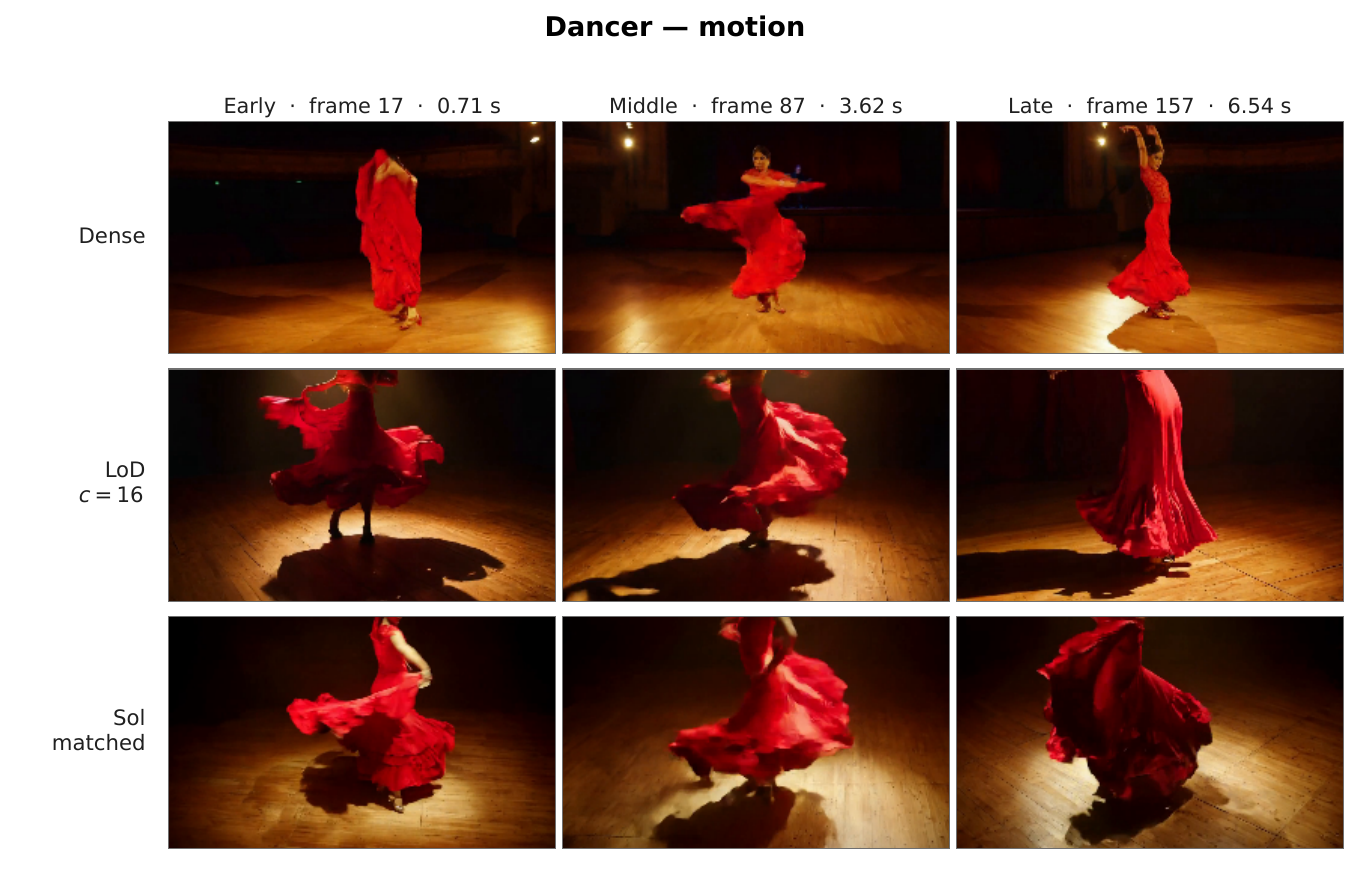}
    \caption{Qualitative comparison on the motion-intensive
Dancer prompt. Columns show aligned frames at 10\%, 50\%, and 90\% of the video;
rows compare dense BF16 attention, Video LoD at coefficient $c=16$, and
pair-matched BF16 Sol attention. Video LoD evaluates 12.2640\% of dense
pair-equivalent attention, compared with 12.2586\% for Sol.}
\end{figure}

\begin{figure}
    \centering
    \includegraphics[width=1\linewidth]{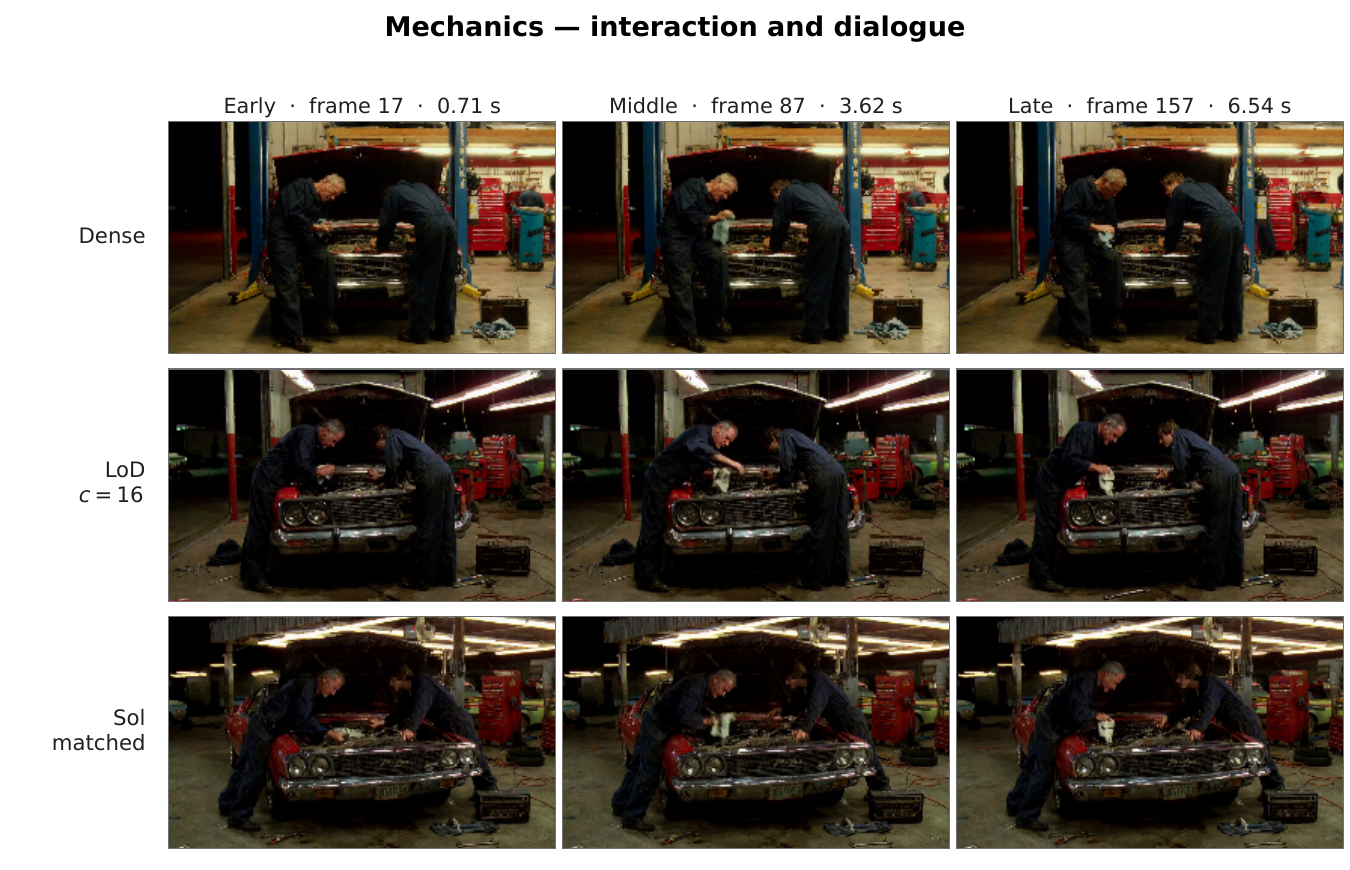}
    \caption{Qualitative comparison on the Mechanics
prompt. Columns show aligned frames at 10\%, 50\%, and 90\% of the video; rows
compare dense BF16 attention, Video LoD at coefficient $c=16$, and pair-matched
BF16 Sol attention. Video LoD evaluates 12.2952\% of dense pair-equivalent
attention, compared with 12.3111\% for Sol.}
\end{figure}

\begin{figure}
    \centering
    \includegraphics[width=1\linewidth]{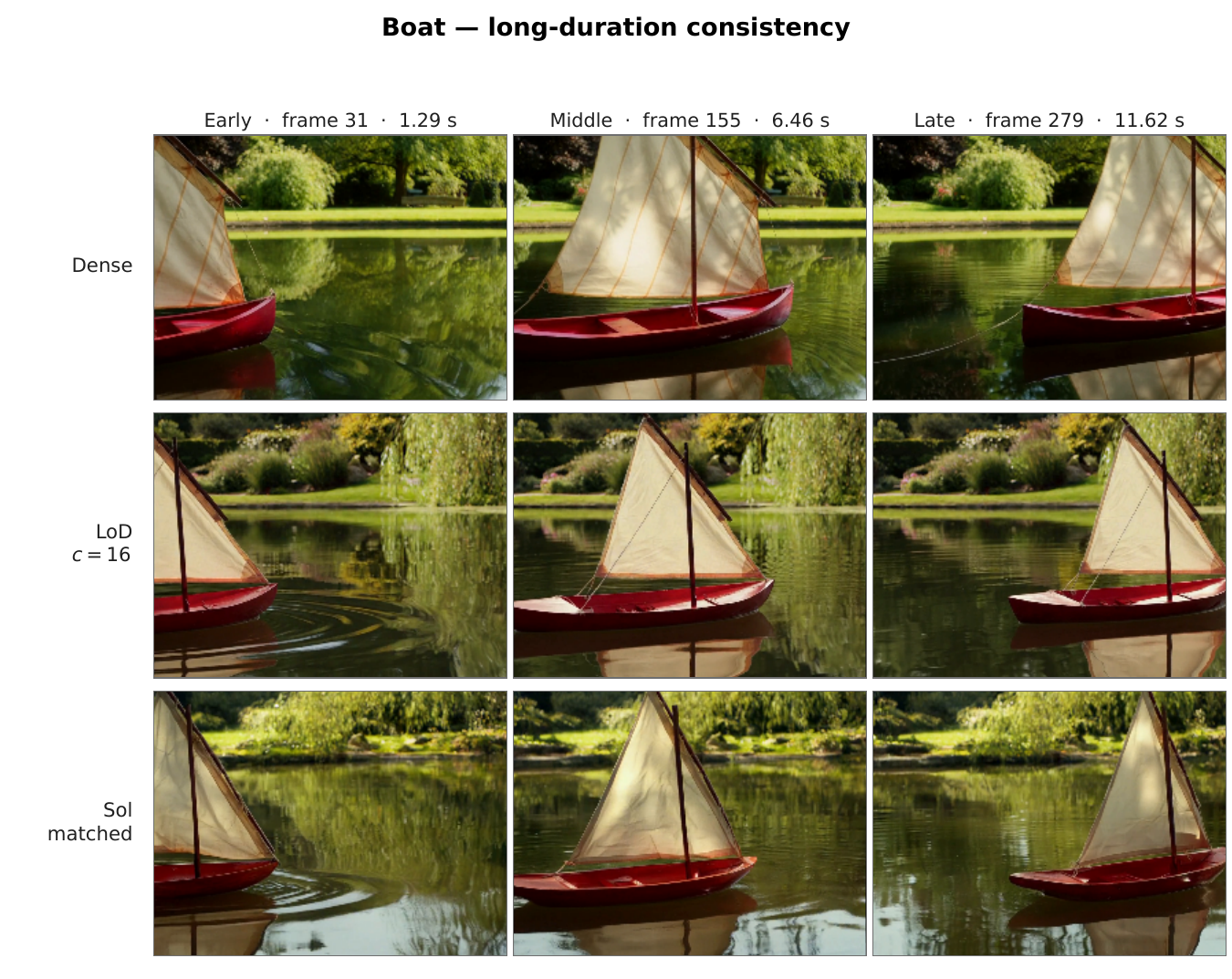}
    \caption{Qualitative comparison on the longer Boat prompt.
Columns show aligned frames at 10\%, 50\%, and 90\% of the video; rows compare
dense BF16 attention, Video LoD at coefficient $c=16$, and pair-matched BF16
Sol attention. Video LoD evaluates 10.4369\% of dense pair-equivalent attention,
compared with 10.4095\% for Sol.
}
\end{figure}

\begin{table}[h]
\centering
\caption{Video LoD VBench}
\label{tab:vbench}
\resizebox{\textwidth}{!}{
\begin{tabular}{lrrrrrrr}
\toprule
Prompt & Attn & c equivalent & Subject & Background & AMT motion & Aesthetic & Imaging \\
& & & consistency & consistency & smoothness & quality & quality \\
\midrule
\midrule
Starship
& Dense & $\infty$ & 0.893197 & 0.924270 & 0.991669 & 0.654067 & 56.7572 \\
\midrule
& LoD & 16 & 0.839799 & 0.927810 & \textbf{0.987995} & \textbf{0.618808} & \textbf{60.4497} \\
& Sol & 16 & \textbf{0.879203} & \textbf{0.951966} & 0.987180 & 0.534656 & 53.6701 \\
\midrule
& LoD & 64 & \textbf{0.855551} & 0.916341 & \textbf{0.991836} & \textbf{0.634905} 
& \textbf{57.3854} \\
& Sol & 64 & 0.853396 & \textbf{0.943052} & 0.990233 & 0.607397 & 54.4782 \\
\midrule
\midrule
Mechanics
& Dense & $\infty$ & 0.990558 & 0.977106 & 0.996943 & 0.682821 & 77.6078 \\
\midrule
& LoD & 16 & 0.987879 & 0.983610 & \textbf{0.995666} & 0.667480 & 65.5043 \\
& Sol & 16 & \textbf{0.988655} & \textbf{0.984275} & 0.995326 & \textbf{0.682173} & \textbf{65.9876} \\
\midrule
& LoD & 64 & 0.989721 & 0.974463 & 0.996933 & \textbf{0.717753} & 74.1687 \\
& Sol & 64 & \textbf{0.992579} & \textbf{0.984999} & \textbf{0.997010} & 0.675868 & \textbf{75.3590} \\
\midrule
\midrule
Dancer
& Dense & $\infty$ & 0.835701 & 0.923646 & 0.990344 & 0.614466 & 60.3605 \\
\midrule
& LoD & 16 & \textbf{0.849628} & \textbf{0.951011} & \textbf{0.978198} & \textbf{0.605372} & 57.9578 \\
& Sol & 16 & 0.830238 & 0.931357 & 0.972222 & 0.602629 & \textbf{60.0304} \\
\midrule
& LoD & 64 & \textbf{0.839046} & \textbf{0.935635} & 0.979990 & \textbf{0.586249} & 50.7615 \\
& Sol & 64 & 0.818861 & 0.934604 & \textbf{0.981581} & 0.573794 & \textbf{62.3608} \\
\midrule
\midrule
Boat 
& Dense & $\infty$ & 0.885720 & 0.930339 & 0.994445 & 0.656681 & 58.6513 \\
\midrule
& LoD & 16 & 0.893688 & \textbf{0.945617} & 0.992406 & \textbf{0.691831} & 64.6896 \\
& Sol & 16 & \textbf{0.921653} & 0.926657 & \textbf{0.992423} & 0.670192 & \textbf{66.4908} \\
\midrule
& LoD & 64 & \textbf{0.879390} & 0.924774 & 0.992015 & 0.645682 & 66.4601 \\
& Sol & 64 & 0.829222 & \textbf{0.931478} & \textbf{0.993625} & \textbf{0.647736} & \textbf{69.2625} \\
\midrule
\bottomrule
\end{tabular}
}
\end{table}

\begin{table}[h]
\centering
\caption{Video LoD custom frame-aligned similarity on DINO and CLIP}
\label{tab:dino-clip}
\resizebox{\textwidth}{!}{
\begin{tabular}{lrrrrrr}
\toprule
Prompt & Attn & c equivalent & DINO mean & DINO worst 10\% & CLIP mean & CLIP worst 10\% \\
\midrule
\midrule
Starship
& LoD & 16 & 0.620906 & 0.461145 & 0.850009 & 0.799479 \\
& Sol & 16 & \textbf{0.683981} & \textbf{0.592460} & \textbf{0.866216} & \textbf{0.817414} \\
\midrule
Starship
& LoD & 64 & 0.682222 & 0.613587 & \textbf{0.903632} & \textbf{0.869562} \\
& Sol & 64 & \textbf{0.714520} & \textbf{0.659436} & 0.903249 & 0.841328 \\
\midrule
\midrule
Mechanics
& LoD & 16 & \textbf{0.780892} & \textbf{0.761560} & \textbf{0.857145} & \textbf{0.827693} \\
& Sol & 16 & 0.668671 & 0.655182 & 0.792735 & 0.757200 \\
\midrule
Mechanics
& LoD & 64 & 0.914644 & 0.906506 & \textbf{0.943961} & \textbf{0.912126} \\
& Sol & 64 & \textbf{0.920361} & \textbf{0.910375} & 0.917834 & 0.876747 \\
\midrule
\midrule
Dancer
& LoD & 16 & 0.637327 & \textbf{0.521716} & \textbf{0.870477} & \textbf{0.813411} \\
& Sol & 16 & \textbf{0.651783} & 0.513389 & 0.860865 & 0.783104 \\
\midrule
Dancer
& LoD & 64 & 0.633619 & 0.528246 & \textbf{0.858110} & \textbf{0.791336} \\
& Sol & 64 & \textbf{0.688680} & \textbf{0.590635} & 0.852634 & 0.782058 \\
\midrule
\midrule
Boat
& LoD & 16 & \textbf{0.819582} & \textbf{0.765188} & \textbf{0.926967} & \textbf{0.869047} \\
& Sol & 16 & 0.788946 & 0.708722 & 0.907683 & 0.810188 \\
\midrule
Boat
& LoD & 64 & 0.847989 &  0.815507 & 0.906562 & 0.789498 \\
& Sol & 64 & 0.\textbf{873320} & \textbf{0.835806} & \textbf{0.915267} & \textbf{0.831082} \\
\midrule
\bottomrule
\end{tabular}
}
\end{table}

\begin{table}[h]
\centering
\caption{Video LoD Speed}
\label{tab:video-speed}
\resizebox{\textwidth}{!}{
\begin{tabular}{lrrrrr}
\toprule
Prompt & Attn & c equivalent & pair-equivalent attention & Seconds/step & Speedup vs dense \\
\midrule
\midrule
Starship 
& Dense & $\infty$ & 100.0000\% & 12.709 & 1.00x \\
\midrule
& LoD & 16 & 12.2987\% & 4.285 & 2.97x \\
& Sol & 16 & 12.2948\% & 4.269 & 2.98x \\
\midrule
& LoD & 64 & 33.5783\% & 6.710 s & 1.89× \\
& Sol & 64 & 33.5865\% & 6.530 s & 1.95× \\
\midrule
\midrule
Mechanics
& Dense & $\infty$ & 100.000\% & 12.728 & 1.00× \\
\midrule
& LoD & 16 & 12.295\% & 4.286 & 2.97× \\
& Sol & 16 & 12.311\% & 4.224 & 3.01× \\
\midrule
& LoD & 64 & 33.576\% & 6.718 & 1.89× \\
& Sol & 64 & 33.585\% & 6.465 & 1.97× \\
\midrule
\midrule
Dancer
& Dense & $\infty$ & 100.000\% & 12.691 & 1.00× \\
\midrule
& LoD & 16 & 12.264\% & 4.274 & 2.97× \\
& Sol & 16 & 12.259\% & 4.235 & 3.00× \\
\midrule
& LoD & 64 & 33.552\% & 6.708 & 1.89× \\
& Sol & 64 & 33.542\% & 6.488 & 1.96× \\
\midrule
\midrule
Boat 
& Dense & $\infty$ & 100.0000\% & 24.0030 & 1.00x \\
\midrule
& LoD & 16 & 10.4369\% & 6.5070 & 3.69x \\
& Sol & 16 & 10.4095\% & 6.3397 & 3.79x \\
\midrule
& LoD & 64 & 28.2729\% & 10.6336 & 2.26x \\
& Sol & 64 & 28.2578\% & 10.1470 & 2.37x \\
\bottomrule
\end{tabular}
}
\end{table}

\begin{table}[h]
\centering
\caption{Video LoD Starship Timing Sweep across clip lengths}
\label{tab:video-duration-sweep}
\begin{tabular}{lrrrrr}
\toprule
Frames & Attn & c equivalent & pair-equivalent attention & Seconds/step & Speedup vs dense \\
\midrule
\midrule
175 & Dense & $\infty$ & 100\% & 12.709 & 1x \\
175 & LoD & 16 & 12.2987\% & 4.285 & 2.97x \\
175 & Sol & 16 & 12.2948\% & 4.269 & 2.98x \\
\midrule
243 & Dense & $\infty$ & 100\% & 22.952 & 1x \\
243 & LoD & 16 & 10.3447\% & 6.234 & 3.68x \\
243 & Sol & 16 & 10.3359\% & 6.240 & 3.68x \\
\midrule
379 & Dense & $\infty$ & 100\% & 52.458 & 1x \\
379 & LoD & 16 & 8.1756\% & 10.587 & 4.95x \\
379 & Sol & 16 & 8.1750\% & 10.708 &  4.90x \\
\bottomrule
\end{tabular}
\end{table}

\end{document}